%% file: main.tex
\documentclass[letterpaper,journal]{IEEEtran}

\usepackage{amsmath,amssymb}
\usepackage{graphicx}
\usepackage{booktabs}
\usepackage{multirow}
\usepackage[ruled,vlined]{algorithm2e}
\usepackage{placeins}
\usepackage{cite}
\usepackage[hyphens]{url}

\usepackage[hidelinks]{hyperref}

\begin{document}

\title{GLSense: Continual WiFi Sensing under\\Activity and Domain Changes}
\author{Zhiyong~Zheng, Ke~Xu, and Jiangtao~Wang%
\thanks{Zhiyong Zheng, Ke Xu, and Jiangtao Wang are with the Suzhou Institute for Advanced Research, University of Science and Technology of China, Suzhou 215000, China; the School of Artificial Intelligence and Data Science, University of Science and Technology of China, Hefei 230026, China; and the Suzhou Big Data \& AI Research and Engineering Center, Suzhou, China.}%
\thanks{(Corresponding authors: Ke Xu and Jiangtao Wang.)}%
\thanks{This work has been submitted to IEEE for possible publication. Copyright may transfer without notice, after which this version may no longer be accessible.}}
\maketitle

\input{sections/abstract}

\input{sections/introduction}
\input{sections/related-work}
\input{sections/preliminary}
\input{sections/methodology}
\input{sections/experiments}
\input{sections/conclusion}

\bibliographystyle{IEEEtran}
\bibliography{references}

\end{document}

%% file: sections/abstract.tex
\begin{abstract}
WiFi sensing has emerged as an important sensing technology with broad applications in real-world scenarios. Practical deployments require models to adapt to intertwined activity and domain changes, which may occur simultaneously within a learning stage, without suffering from catastrophic forgetting. To address this challenge, we propose GLSense, a continual WiFi sensing framework that separates domain adaptation from activity expansion. Motivated by the inherent separability of WiFi sensing domains, GLSense assigns each domain a dedicated analytic expert consisting of a learnable projection layer constructed using Redundancy-Aware Task-Aligned Projection (RTAP) and a recursive least squares (RLS) classifier. The RTAP module constructs a domain-specific projection space by selecting informative basis nodes while discouraging redundant responses. The RLS classifier enables efficient closed-form updates for sequentially arriving activities, yielding a solution equivalent to joint training on all observed data. Extensive experiments demonstrate that GLSense achieves superior performance compared to state-of-the-art methods in continual WiFi sensing under intertwined activity and domain changes.

\end{abstract}

%% file: sections/introduction.tex
\section{Introduction}

WiFi sensing has emerged as a promising technology for human activity recognition (HAR) and has been applied across a range of fields, including healthcare monitoring~\cite{ge2022contactless} and smart homes~\cite{ren2020liquid}. Compared with other sensing modalities such as vision, WiFi sensing-based HAR offers broad availability, low cost, and robustness to illumination variations~\cite{ma2019wifi, yan2025pushing}. It recognizes human activities from Channel State Information (CSI), which captures activity-induced changes in WiFi signals and can be extracted from modern WiFi devices~\cite{zhang2026wi,wang2026survey}.

For WiFi sensing, conventional deep learning models~\cite{lu2026spiking, li2021two} are typically trained and evaluated on static datasets and exhibit limited plasticity for acquiring knowledge from new sensing scenarios or new activities. However, real-world deployment requires models to continuously acquire new knowledge. Consequently, developing models capable of learning in dynamic environments is imperative. A straightforward solution is fine-tuning on newly arrived data, but this leads to \textbf{catastrophic forgetting}~\cite{li2025consense}, which causes the model to lose previous knowledge while learning new data.

\begin{figure}[t]
    \centering
    \includegraphics[width=\columnwidth]{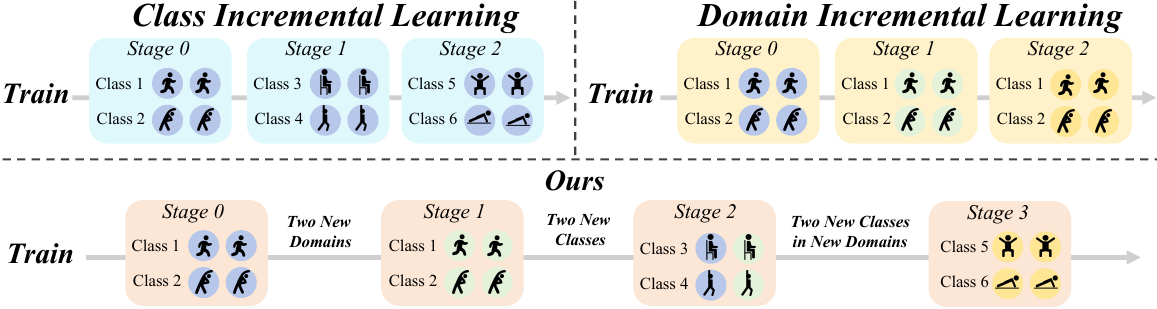}
    \caption{Comparison of class incremental and domain incremental learning with our incremental learning scenario. Different circle backgrounds indicate different domains, e.g., different users or sensing scenes.}
    \label{fig:task-setting}
\end{figure}

To address catastrophic forgetting in WiFi sensing, existing methods mainly follow two paradigms. \textbf{Class-incremental methods~\cite{fu2024ccs} study activity expansion under a fixed domain, whereas domain-incremental methods~\cite{he2025robust} study domain evolution under a fixed activity space.} As illustrated in Figure~\ref{fig:task-setting}, these methods assume that changes occur along only one dimension (either new activity or new domain) at each stage. \textbf{In practical WiFi sensing, however, activity and domain changes can be intertwined within the same learning stream.} A single stage may introduce new activities, new domains, or both simultaneously. An intuitive approach is to apply existing class incremental learning methods in a shared representation space, expanding the classifier for new activities and using replay or parameter regularization to mitigate forgetting when new domains arrive. However, the same activity can exhibit substantially different CSI distributions across domains. Adapting the shared model to a new domain may therefore shift the decision boundaries needed to recognize activities in earlier domains. Meanwhile, incorporating new activities requires preserving their separation from existing activities across these different distributions. These coupled demands can interfere with previously learned activity-domain knowledge. Therefore, this paper aims to investigate how to reduce this interference under intertwined activity and \mbox{domain changes}.

Compared with activity expansion, domain shift poses a more fundamental obstacle in WiFi sensing due to its unique signal propagation mechanism. CSI used for WiFi sensing is a composite signal consisting of static and dynamic components. The static components are determined by domain-specific factors, such as the sensing scene and users' physical characteristics, whereas the dynamic components are induced by human activities. Since the static components often dominate the  signal~\cite{song2024finersense}, CSI representations are highly sensitive to domain changes, and even minor variations in the sensing conditions can substantially reshape their underlying structure~\cite{zhang2026beyond}. Consequently, the same activity may exhibit distinct CSI patterns across domains. This differs fundamentally from vision-based sensing, where domain shifts mainly affect background styles while preserving target semantics~\cite{zhou2021domain}. As illustrated in Figure~\ref{fig:domain-gap-metrics}(a), the visual target remains semantically recognizable across styles, whereas CSI traces of the same activity exhibit markedly different structures across domains. Therefore, domain shifts in WiFi sensing can alter the entire CSI representation, making adaptation more challenging.

Although severe domain shifts hinder model learning, they also cause different domains to exhibit distinctive and naturally separable representation patterns. This property suggests handling domain adaptation and activity expansion separately: \textbf{domain changes can be handled by allocating domain-specific learning spaces, while activity expansion can be performed within the corresponding domain space.} Organizing knowledge in this manner avoids forcing different domains into a fully shared parameter space and thereby reduces knowledge interference.

Motivated by this insight, we propose GLSense, a replay-free continual WiFi sensing framework that handles intertwined activity and domain changes through domain-level expert allocation and within-domain activity learning. \textbf{Specifically, a new domain triggers the construction of an independent analytic expert, while newly arriving activities incrementally update only the expert associated with their domain. When both occur simultaneously, GLSense constructs a new expert and fits it with the incoming activities.} At inference time, a shared domain router predicts the domain without requiring domain labels and routes each sample to its corresponding expert. To support replay-free, gradient-free adaptation with low overhead, each expert pairs a learnable projection layer with a Recursive Least Squares (RLS) classifier that performs closed-form incremental updates. Rather than relying on conventional task-agnostic random projections that introduce task-irrelevant or redundant nodes, we develop a Redundancy-Aware Task-Aligned Projection (RTAP) module that incrementally selects informative, complementary basis nodes to form a compact domain-specific projection space. The main contributions of this work are summarized as follows:
\begin{itemize}
    \item We propose GLSense, a replay-free continual WiFi sensing framework with domain-specific analytic experts and domain-label-free routing. It handles the arrival of new activities, new domains, or both simultaneously within a unified pipeline.

    \item Motivated by the natural separability of CSI representations across domains, we assign each domain an independent analytic expert to decouple domain adaptation from activity expansion and reduce \mbox{cross-domain interference}.

    \item We develop RTAP, an adaptive projection learning module that replaces task-agnostic random projections by incrementally selecting informative, non-redundant basis nodes tailored to each domain.

    \item We conduct extensive experiments on two public WiFi sensing datasets across diverse incremental schedules and pair coverage levels, demonstrating that GLSense achieves superior recognition accuracy and lower forgetting than state-of-the-art baselines while reducing training-time and storage overhead.
\end{itemize}

%% file: sections/related-work.tex
\section{Related Work}

\subsection{WiFi Sensing-Based HAR}

Since WiFi sensing-based HAR offers contactless monitoring, low cost, and robustness to lighting variations, extensive research on WiFi sensing-based HAR has been conducted.

Some studies focus on exploring neural architectures for WiFi sensing-based HAR. Since CSI contains activity-related variations across time and channels, neural architectures must learn discriminative representations of these patterns while maintaining computational efficiency for practical deployment. ABLSTM~\cite{chen2018wifi} combines bidirectional temporal modeling with attention to emphasize CSI features relevant to activity recognition. THAT~\cite{li2021two} adopts a two-stream architecture that captures time-over-channel and channel-over-time features using multi-scale convolution-augmented Transformers. Parallel self-attention and convolution make THAT time-efficient. ActivityMamba~\cite{luo2025activitymamba} combines CNNs for local feature extraction with Mamba for global context modeling to achieve efficient HAR. These studies tailor neural architectures to CSI structure, balancing recognition performance and computational cost.

Some studies focus on exploring cross-domain learning. Changes in sensing conditions can induce substantial domain shifts in CSI. Models trained in a source domain may therefore perform poorly in a target domain. These studies can be broadly categorized into domain adaptation (DA)~\cite{zhao2025crossfi,zhao2025knn} and domain generalization (DG)~\cite{liu2023generalizing,wang2022airfi}. DA uses target-domain data to adapt a model trained in a source domain to the target distribution. Wi-Learner~\cite{feng2022wi} combines Doppler-based signal processing, a convolutional autoencoder, and meta-learning to adapt to new sensing domains using one labeled sample per gesture. WiSDA~\cite{jiao2024wisda} transforms CSI into images and uses weighted cosine similarity to align subdomain feature distributions, thereby learning domain-independent representations. DG aims to generalize from source domains to unseen target domains without accessing target-domain data during training. WiGRUNT~\cite{gu2022wigrunt} uses a ResNet backbone with spatial and temporal attention to focus on domain-independent gesture features in CSI. WiSR~\cite{liu2023wisr} randomizes subcarrier styles and applies adversarial training to learn domain-invariant representations from multiple source domains.

The above DA and DG studies evaluate a single cross-domain task with fixed activity and domain sets, focusing on adaptation or generalization to a target domain. In contrast, our task consists of multiple consecutive learning stages, each introducing new activities, new domains, or both simultaneously. After each stage, the model must recognize all activity-domain pairs observed so far, including those learned at earlier stages. The challenge is therefore to repeatedly acquire new knowledge while preserving past knowledge \mbox{throughout the sequence}.

\subsection{Continual Learning for WiFi Sensing}

Continual learning, also termed incremental learning, aims to enable models to sequentially acquire new knowledge while mitigating the catastrophic forgetting of previously learned information~\cite{feng2026forever,feng2025aimmerging}. To adapt sensing models to continuously changing environments, a series of continual learning frameworks tailored for WiFi sensing have been proposed. Based on task configurations, these methods can be broadly categorized into two paradigms: class incremental learning~\cite{li2025consense, fu2024ccs, zhang2025carec, 11721429}, which handles the expansion of the activity space, and domain incremental learning~\cite{he2025robust}, which addresses persistent domain shifts. Although these studies typically consider changes along a single dimension, practical WiFi sensing may involve new activities and new domains arriving within the same stage. GLSense addresses this broader setting of intertwined activity and domain changes across successive stages.
Crucially, GLSense exhibits two properties that make it particularly suitable for WiFi sensing: (1) unlike replay-based methods that retain historical samples for subsequent training~\cite{zhang2025carec}, GLSense is entirely replay-free, avoiding additional memory requirements and potential data privacy concerns; and (2) it performs incremental updates without gradient-based optimization, replacing iterative gradient descent with efficient closed-form matrix operations to support rapid on-device adaptation with low computational overhead.

%% file: sections/preliminary.tex
\section{Preliminary and Motivation}

\subsection{Problem Statement}
\label{sec:problem-statement}
We study replay-free continual WiFi sensing over stages $n\in\{0,\ldots,N\}$, where $n=0$ is the base stage and $N$ is the final stage. At stage $n$, the training set $D_n^{\mathrm{train}}=\{(x_n^i,y_n^i,s_n^i)\}_{i=1}^{M_n}$ contains $M_n$ samples with inputs, activity labels, and domain labels, and $\mathbf{X}_n=(x_n^1,\ldots,x_n^{M_n})$ denotes its input batch. Let $\mathcal{Y}_n$ and $\mathcal{S}_n$ denote the cumulative activity and domain sets. Their newly introduced subsets are $\Delta\mathcal{Y}_n=\mathcal{Y}_n\setminus\mathcal{Y}_{n-1}$ and $\Delta\mathcal{S}_n=\mathcal{S}_n\setminus\mathcal{S}_{n-1}$, with $\Delta\mathcal{Y}_0=\mathcal{Y}_0$ and $\Delta\mathcal{S}_0=\mathcal{S}_0$. Both $\Delta\mathcal{Y}_n$ and $\Delta\mathcal{S}_n$ may be nonempty at the same incremental stage, requiring activity expansion and domain adaptation within a single stage update.

As $\mathcal{Y}_n$ and $\mathcal{S}_n$ expand, new activity-domain pairs $(y,s)$ become eligible for training, where $(y,s)$ denotes activity $y$ performed in domain $s$. These pairs combine newly introduced activities with domains in $\mathcal{S}_n$, or newly introduced domains with activities in $\mathcal{Y}_n$. However, the arrival of an activity or domain does not guarantee training data for every such combination. Let $\mathcal{E}_n$ denote the pairs actually represented in $D_n^{\mathrm{train}}$. Thus, for $n\geq1$,
\begin{equation}
\label{eq:eligible-pairs}
\mathcal{E}_n\subseteq
(\Delta\mathcal{Y}_n\!\times\!\mathcal{S}_n)
\cup(\mathcal{Y}_n\!\times\!\Delta\mathcal{S}_n).
\end{equation}
We use pair coverage to describe which of these eligible pairs are represented in training. To simulate realistic scenarios, we study both full and partial coverage. Full coverage means that training data are provided for every pair in this set. In this case, $\mathcal{E}_n$ equals the set on the right-hand side of~\eqref{eq:eligible-pairs}. Partial coverage means that only a subset of these pairs is represented in training. In this case, $\mathcal{E}_n$ is a proper subset of the set on the right-hand side of~\eqref{eq:eligible-pairs}. Pairs omitted at their eligible stage remain unobserved throughout the sequence. The base stage is fully covered, with $\mathcal{E}_0=\mathcal{Y}_0\times\mathcal{S}_0$.

The cumulative set of training-observed pairs after stage $n$ is
\begin{equation}
\mathcal{O}_n=\bigcup_{k=0}^{n}\mathcal{E}_k
\subseteq\mathcal{Y}_n\times\mathcal{S}_n.
\end{equation}

At stage $n$, GLSense updates using only $D_n^{\mathrm{train}}$, without retaining or replaying historical raw samples. After updating, we evaluate activity recognition on a held-out test set $D_n^{\mathrm{test}}$ drawn from all pairs in $\mathcal{O}_n$, including previously observed pairs. Domain labels are available during training but are not supplied at inference. The objective is to learn from newly arriving pairs while preserving recognition performance on previously observed pairs.

\subsection{Analysis of WiFi Sensing Data Characteristics}

CSI leverages the spatial multipath effect to capture human activities. The received CSI at carrier frequency $f$ and time $t$ is expressed as:
\begin{equation}
h(f, t) = \sum_{i=1}^{N_p} a_i(f, t)e^{-j2\pi f\tau_i(t)}
\end{equation}
where $N_p$ is the total number of propagation paths, $a_i$ is the complex attenuation, and $\tau_i$ is the propagation delay.

Specifically, these paths can be partitioned into a static structural set $P_s$ and a target-induced dynamic set $P_d$ \cite{wang2015understanding, gu2022wigrunt}, yielding the following formulation:
\begin{equation}
\begin{aligned}
h(f, t) ={}& \sum_{i \in P_s} a_i(f)e^{-j2\pi f \tau_i} \\
&{}+ \sum_{j \in P_d} a_j(f, t)e^{-j2\pi f \tau_j(t)}
\end{aligned}
\end{equation}
Here, the first term represents time-invariant environment structures, while the second term captures time-varying fluctuations induced by moving targets to serve as the physical sensing foundation. Crucially, domain shifts in WiFi sensing are primarily induced by variations in the first term when the system is deployed across different physical spaces. Due to the limited bandwidth of commodity WiFi devices, these static structural reflections are difficult to completely separate or remove from the composite signal. Moreover, they often dominate the composite CSI measurements~\cite{song2024finersense}. Consequently, variations in this task-irrelevant static component can substantially reshape CSI representations, leading to severe domain shifts.

To further examine how this signal-level mechanism manifests in learned representations, we analyze the feature-space characteristics of vision and WiFi sensing modalities using the DomainNet~\cite{peng2019moment} and XRF55~\cite{wang2024xrf55} datasets, respectively.
Both datasets are configured with 55 categories.
For DomainNet, Real and Clipart serve as the source and target domains, with a ResNet-50~\cite{he2016deep} trained on Real via category-level cross-entropy loss.
For XRF55, User A and User B serve as the source and target domains, with a UNet~\cite{wang2023u} trained on User A via activity-level cross-entropy loss.
During training, the target domain is kept  unseen. The frozen backbones are then used to extract features from both domains.

\begin{figure}[t]
    \centering
    \includegraphics[width=\columnwidth]{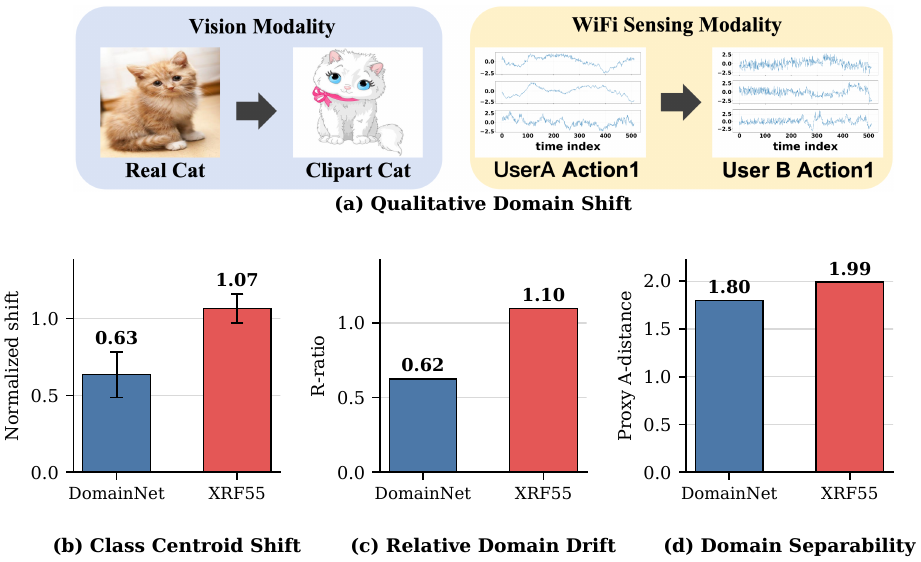}
    \caption{Qualitative and quantitative comparison of domain shifts on DomainNet (Real $\rightarrow$ Clipart) and XRF55 (User A $\rightarrow$ User B). Error bars denote variation across categories.}
    \label{fig:domain-gap-metrics}
\end{figure}

We first quantify the class-conditional domain shift using the mean normalized class-centroid shift:
\begin{equation}
\bar{\Delta}=\frac{1}{|\mathcal{C}|}\sum_{c\in\mathcal{C}}
\left\|\boldsymbol{\mu}_{c}^{s}-\boldsymbol{\mu}_{c}^{t}\right\|_2,
\end{equation}
where $\mathcal{C}$ is the shared category set, and $\boldsymbol{\mu}_{c}^{s}$ and $\boldsymbol{\mu}_{c}^{t}$ are the centroids of the $\ell_2$-normalized source and target features for category $c$. As shown in Figure~\ref{fig:domain-gap-metrics}(b), the mean normalized class-centroid shift increases from 0.63 on DomainNet to 1.07 on XRF55, demonstrating that WiFi sensing undergoes substantially stronger class-conditional domain shift.

We then examine whether such domain displacement is strong enough to overwhelm activity-discriminative information using the R-ratio:
\begin{equation}
\mathrm{R\mbox{-}ratio}=\frac{\frac{1}{|\mathcal{C}|}\sum_{c\in\mathcal{C}}D_{\cos}(\mathcal{Z}_{c}^{s},\mathcal{Z}_{c}^{t})}
{\frac{1}{|\mathcal{P}|}\sum_{(i,j)\in\mathcal{P}}D_{\cos}(\mathcal{Z}_{i}^{s},\mathcal{Z}_{j}^{s})},
\end{equation}
where $\mathcal{Z}_{c}^{s}$ and $\mathcal{Z}_{c}^{t}$ are the source and target features of category $c$, and $D_{\cos}$ is the average pairwise cosine distance. $\mathcal{P}$ contains all category pairs. The numerator measures same-category cross-domain displacement, while the denominator measures source-domain inter-class separation. As shown in Figure~\ref{fig:domain-gap-metrics}(c), XRF55 yields an R-ratio of 1.10, compared with 0.62 on DomainNet. Since the R-ratio exceeds 1, changing the user displaces the same activity more than changing the activity itself, indicating that domain variation may overwhelm activity-discriminative semantics. Under such strong domain variation, a shared representation space must reduce large cross-domain discrepancies within each activity while preserving the separation between different activities. Balancing these objectives becomes particularly challenging during continual learning, where previously observed data are unavailable when new domains or activities arrive.

Although strong domain variation complicates cross-domain activity discrimination, it also produces prominent domain-specific patterns in the representation space, suggesting that different domains may be readily distinguishable. To verify this property, we evaluate domain separability using Proxy A-distance (PAD):
\begin{equation}
\bar{\epsilon}=1-\frac{1}{5}\sum_{r=1}^{5}\mathrm{Acc}_r,
\qquad
\mathrm{PAD}=\left[2(1-2\bar{\epsilon})\right]_{0}^{2},
\end{equation}
where $\mathrm{Acc}_r$ is the held-out accuracy of a linear source--target discriminator in split $r$, and $[\cdot]_{0}^{2}$ clips its argument to $[0,2]$. We repeat the evaluation five times. In each run, 70\% of the normalized features extracted by the frozen backbone are used to train the discriminator, and the remaining 30\% are used for testing, while preserving the source--target proportion. PAD is computed from the average test accuracy. It ranges from 0 for indistinguishable domains to 2 for perfectly separable domains. As shown in Figure~\ref{fig:domain-gap-metrics}(d), XRF55 reaches 1.99, confirming that its domains are nearly linearly separable. The strong domain separability makes domain-specific decomposition feasible and motivates us to assign each domain an independent analytic expert. This design avoids the need to jointly reduce large cross-domain discrepancies within each activity and preserve inter-activity separation in a shared representation space.

\begin{figure*}[t]
    \centering
    \includegraphics[width=\textwidth]{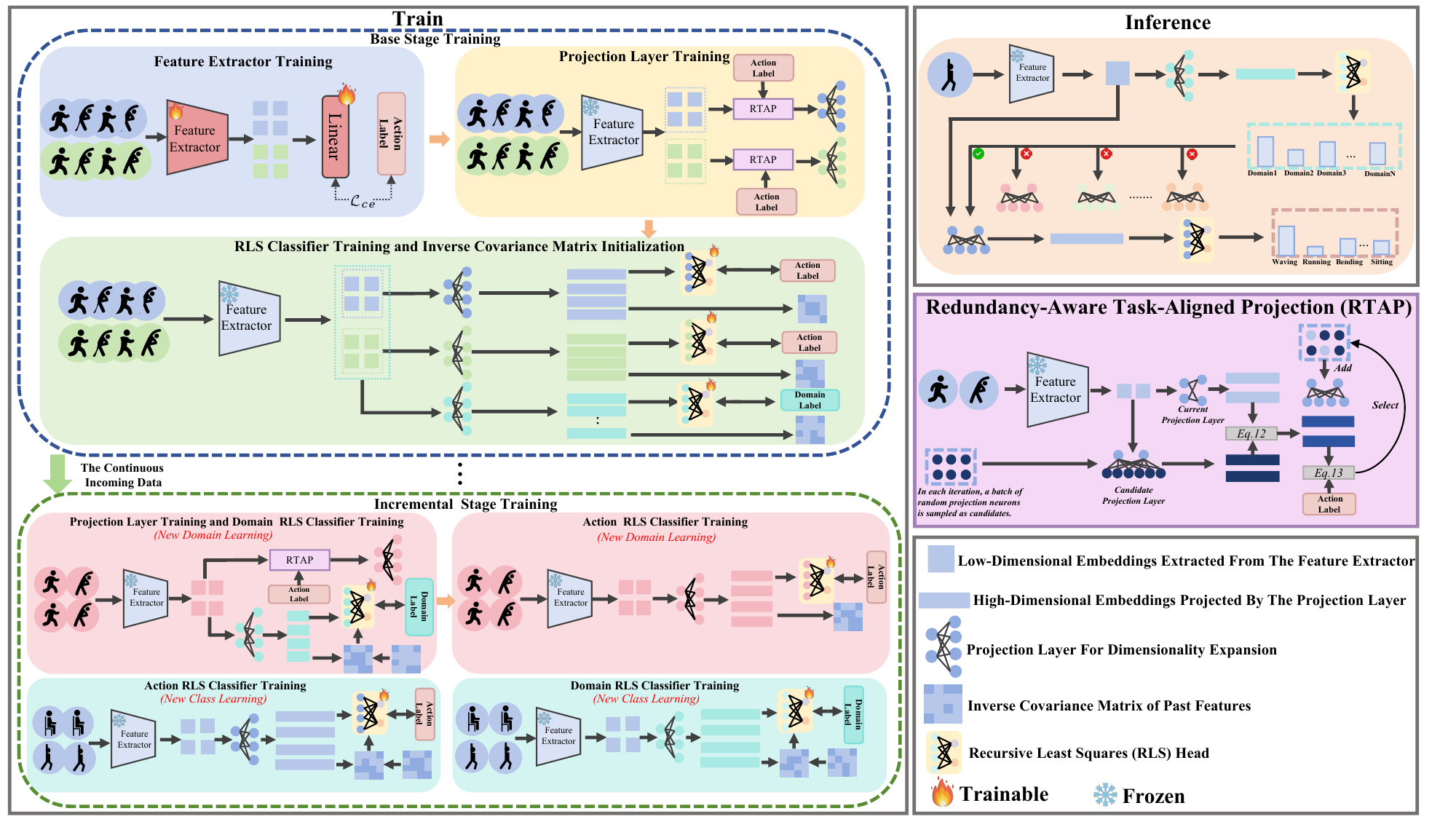}
    \caption{Overview of GLSense. At the base stage, the feature extractor is trained and frozen, after which RTAP constructs domain-specific projection layers and the RLS heads are initialized. During incremental learning, new activities update the corresponding action heads, while new domains receive independent projection layers and RLS heads. At inference, the predicted domain routes each sample to its corresponding action classifier.}
    \label{fig:pipeline}
\end{figure*}

\subsection{Revisiting the Analytic Learning Paradigm}

Analytic learning~\cite{zhuang2022acil} reformulates replay-free continual learning as a recursive least-squares problem, whose closed-form solution enables recursive updates without retaining historical samples. This paradigm has been widely applied across diverse domains~\cite{zhuang2024gacl,yue2024mmal,xiao2025analytic,fan2025calm}.

A backbone $\phi_{\Theta}(\cdot)$, parameterized by $\Theta$, is first trained at the base stage and then frozen, mapping $\mathbf{X}_n$ from $D_n^{\mathrm{train}}$ to $\mathbf{Z}_n=\phi_{\Theta}(\mathbf{X}_n)\in\mathbb{R}^{M_n\times d}$, where $d$ is the backbone feature dimension. To enhance linear separability, a random projection $\mathbf{U}\in\mathbb{R}^{d\times L}$ lifts these features as $\mathbf{H}_n=g(\mathbf{Z}_n\mathbf{U})\in\mathbb{R}^{M_n\times L}$, where $L$ is the projection dimension and $g(\cdot)$ is a nonlinear activation. Let $\mathbf{Y}_n\in\mathbb{R}^{M_n\times|\mathcal{Y}_n|}$ be the one-hot activity-label matrix. The analytic classifier $\mathbf{W}\in\mathbb{R}^{L\times|\mathcal{Y}_n|}$ then minimizes ridge regression over all observed stages:
\begin{equation}
\min_{\mathbf{W}}\sum_{k=0}^{n}\|\mathbf{H}_k\mathbf{W}-\mathbf{Y}_k\|_F^2
+\lambda\|\mathbf{W}\|_F^2.
\end{equation}
Here, $\lambda>0$ is the ridge regularization coefficient, $\|\cdot\|_F$ denotes the Frobenius norm, and historical target matrices are zero-padded to the current activity dimension. At the base stage, $\mathbf{R}_0=(\mathbf{H}_0^{\top}\mathbf{H}_0+\lambda\mathbf{I})^{-1}$ and $\mathbf{W}_0=\mathbf{R}_0\mathbf{H}_0^{\top}\mathbf{Y}_0$, where $\mathbf{I}$ denotes an identity matrix of compatible size. For $n\geq1$, the exact solution is recursively updated without retaining historical samples:
\begin{equation}
\label{eq:rls-memory}
\resizebox{0.88\columnwidth}{!}{$\displaystyle
\mathbf{R}_n=\mathbf{R}_{n-1}-\mathbf{R}_{n-1}\mathbf{H}_n^{\top}
(\mathbf{I}+\mathbf{H}_n\mathbf{R}_{n-1}\mathbf{H}_n^{\top})^{-1}
\mathbf{H}_n\mathbf{R}_{n-1}
$}
\end{equation}
\begin{equation}
\label{eq:rls-weight}
\mathbf{W}_n=\mathbf{W}_{n-1}+\mathbf{R}_n\mathbf{H}_n^{\top}
(\mathbf{Y}_n-\mathbf{H}_n\mathbf{W}_{n-1}),
\end{equation}
where $\mathbf{R}_n$ is the inverse covariance matrix and $\mathbf{W}_{n-1}$ is zero-padded when $\Delta\mathcal{Y}_n\neq\emptyset$. For fixed features and regularization, these updates recover the joint ridge-regression solution in exact arithmetic without replay. This equivalence concerns the accumulated regression objective and does not imply that classification accuracy on previous stages remains unchanged.

%% file: sections/methodology.tex
\section{Methodology}

\subsection{Overview}
As illustrated in Figure~\ref{fig:pipeline}, GLSense comprises base-stage training, incremental-stage training, and inference. Base-stage training optimizes and freezes the backbone, constructs a projection layer for each initial domain, and initializes the analytic classifiers. Incremental-stage training creates experts for new domains and updates existing experts using the activity-domain pairs available at the current stage. During inference, a shared domain router selects the expert that predicts the activity. Algorithm~\ref{alg:glsense-overall} summarizes the complete training and inference procedure.

At stage $n$, $\mathbf{Y}_n\in\mathbb{R}^{M_n\times|\mathcal{Y}_n|}$ and $\mathbf{D}_n\in\mathbb{R}^{M_n\times|\mathcal{S}_n|}$ are the one-hot activity and domain target matrices, respectively. Their rows follow the sample order in $\mathbf{X}_n$. For a domain $s$, let $M_{n,s}$ be its current-stage sample count. The matrices $\mathbf{Z}_{n,s}\in\mathbb{R}^{M_{n,s}\times d}$ and $\mathbf{Y}_{n,s}\in\mathbb{R}^{M_{n,s}\times|\mathcal{Y}_n|}$ contain its backbone features and activity targets. Each domain-specific target matrix retains columns for all activities observed globally, including activities without training samples in that domain. We use superscripts $a$ and $d$ to distinguish activity-classifier and domain-router states.

\subsection{Base Stage Training}

\subsubsection{Feature Extractor Training}
At the base stage, we train the backbone $\phi_{\Theta}$ and a temporary linear classifier on $D_0^{\mathrm{train}}$ using activity-label-supervised cross-entropy. After training, the temporary classifier is discarded and the backbone parameters $\Theta$ are frozen. For input $x_n^i$, the backbone produces the $d$-dimensional embedding $\mathbf{z}_n^i=\phi_{\Theta}(x_n^i)$. Stacking these embeddings gives $\mathbf{Z}_n=\phi_{\Theta}(\mathbf{X}_n)\in\mathbb{R}^{M_n\times d}$. Subsequent projection construction and analytic updates operate on these features without further changing $\Theta$.

\subsubsection{Projection Layer Training}
Existing analytic continual learning methods use a projection layer to map low-dimensional features into a high-dimensional space, improving their linear separability~\cite{mcdonnell2023ranpac}. Similar to extreme learning machines~\cite{huang2006extreme}, these methods randomly generate the projection parameters and then keep them fixed. Because the generation is independent of the downstream task, the projection may contain task-irrelevant nodes and provide insufficient discriminative capacity~\cite{li2026enhancing}.

We therefore design Redundancy-Aware Task-Aligned Projection (RTAP). Inspired by stochastic configuration networks (SCNs)~\cite{wang2017stochastic}, RTAP uses activity labels to guide stochastic node selection. It also discounts the component of a candidate response already explained by accepted nodes, encouraging complementary projection directions.

For each initial domain $s\in\mathcal{S}_0$, RTAP constructs $\mathbf{U}_s\in\mathbb{R}^{d\times L_s}$ from $(\mathbf{Z}_{0,s},\mathbf{Y}_{0,s})$, where $L_s$ is the number of accepted projection nodes. Let $\mathbf{u}_{s,j}\in\mathbb{R}^{d}$ be candidate $j$ for this domain. Its response across the domain's training samples is
\begin{equation}
\label{eq:rtap-node}
\mathbf{g}_{s,j}=\mathrm{sigmoid}(\mathbf{Z}_{0,s}\mathbf{u}_{s,j}),
\end{equation}
where the sigmoid is applied elementwise. Let $\ell$ be the number of nodes already accepted and $\mathbf{H}_s^{(\ell)}\in\mathbb{R}^{M_{0,s}\times\ell}$ their response matrix. We score each candidate using its ridge-regression residual against the accepted responses
\begin{equation}
\label{eq:rtap-residual}
\begin{aligned}
\widetilde{\mathbf{g}}_{s,j}
&=\mathbf{g}_{s,j}-\mathbf{H}_{s}^{(\ell)}\\
&\quad\cdot\big((\mathbf{H}_{s}^{(\ell)})^{\top}\mathbf{H}_{s}^{(\ell)}+\eta\mathbf{I}\big)^{-1}
(\mathbf{H}_{s}^{(\ell)})^{\top}\mathbf{g}_{s,j},
\end{aligned}
\end{equation}
where $\eta>0$ regularizes the fit and $\mathbf{I}$ is an identity matrix of the required size. The residual $\widetilde{\mathbf{g}}_{s,j}$ discounts the response explained by accepted nodes, allowing RTAP to assess label alignment after accounting for existing responses. When $\ell=0$, we use $\widetilde{\mathbf{g}}_{s,j}=\mathbf{g}_{s,j}$. The task-alignment score is
\begin{equation}
\label{eq:rtap-score}
q_{s,j}=
\frac{\| (\widetilde{\mathbf{g}}_{s,j})^{\top}\mathbf{Y}_{0,s}\|_{F}^{2}}
{\|\widetilde{\mathbf{g}}_{s,j}\|_{2}^{2}\|\mathbf{Y}_{0,s}\|_{F}^{2}}
,
\end{equation}
where $\|\cdot\|_2$ is the Euclidean norm. The numerator measures alignment with the activity targets, while the denominator normalizes candidate and target energy.

RTAP samples candidate vectors uniformly from a predefined sequence of symmetric ranges, using a candidate-pool size $T$ per range. Candidates satisfying $q_{s,j}>\delta$ are eligible, where $\delta\geq0$ is the minimum normalized alignment. Within each sampled pool, eligible candidates are ranked by score. Up to $B$ nodes are accepted per block, continuing through the configured ranges until the block is filled or all ranges have been searched. Here, $B$ is the accepted-block size. The selected node space is then updated before the next block is evaluated. The residual is used only for scoring. Accepted nodes retain their original projection vectors and sigmoid responses.

Construction stops when the projection reaches its size limit $L_s^{\max}$, no eligible candidate remains in the searched ranges, or the ridge-fitting residual falls below tolerance $\tau\geq0$. The residual is obtained by fitting the current response matrix to the activity targets with ridge coefficient $\eta$, and its norm is divided by the square root of the sample count. Consequently, the actual dimension satisfies $L_s\leq L_s^{\max}$. Once constructed, $\mathbf{U}_s$ remains fixed. Its activity features at any later stage are
\begin{equation}
\label{eq:action-expansion}
\mathbf{H}_{n,s}=\mathrm{sigmoid}(\mathbf{Z}_{n,s}\mathbf{U}_s)
\in\mathbb{R}^{M_{n,s}\times L_s}.
\end{equation}
The call $\mathrm{RTAP}(\mathbf{Z}_{n,s},\mathbf{Y}_{n,s})$ in Algorithm~\ref{alg:glsense-overall} denotes this construction with the configured projection settings.

\subsubsection{RLS Classifier Training and Inverse Covariance Matrix Initialization}
Each domain maintains an activity-classifier matrix $\mathbf{W}_{n,s}^{a}\in\mathbb{R}^{L_s\times|\mathcal{Y}_n|}$ and an inverse covariance matrix $\mathbf{R}_{n,s}^{a}\in\mathbb{R}^{L_s\times L_s}$. The classifier maps the domain-specific expanded features to activity scores, while the inverse covariance summarizes the accumulated feature statistics required for recursive updates. With action-head ridge coefficient $\gamma_a>0$, the base-stage states are initialized as
\begin{equation}
\label{eq:action-initialization}
\begin{aligned}
\mathbf{R}_{0,s}^{a}&=(\mathbf{H}_{0,s}^{\top}\mathbf{H}_{0,s}+\gamma_a\mathbf{I})^{-1},\\
\mathbf{W}_{0,s}^{a}&=\mathbf{R}_{0,s}^{a}\mathbf{H}_{0,s}^{\top}\mathbf{Y}_{0,s}.
\end{aligned}
\end{equation}
The same initialization applies to a newly arriving domain at its first stage, using that stage's available samples.

The domain router uses a separate shared random projection $\bar{\mathbf{U}}\in\mathbb{R}^{d\times\bar{L}}$, where $\bar{L}$ is the router projection dimension. We randomly initialize $\bar{\mathbf{U}}$ once and keep it fixed throughout the sequence. The overbar distinguishes this shared router projection from the domain-specific RTAP projections $\mathbf{U}_s$. The router features are
\begin{equation}
\label{eq:router-expansion}
\bar{\mathbf{H}}_n=\mathrm{ReLU}(\mathbf{Z}_n\bar{\mathbf{U}})
\in\mathbb{R}^{M_n\times\bar{L}},
\end{equation}
where ReLU is applied elementwise. The router maintains $\mathbf{W}_n^d\in\mathbb{R}^{\bar{L}\times|\mathcal{S}_n|}$ and $\mathbf{R}_n^d\in\mathbb{R}^{\bar{L}\times\bar{L}}$. Using the domain targets $\mathbf{D}_0$ and ridge coefficient $\gamma_d>0$, its initial states are
\begin{equation}
\label{eq:router-initialization}
\begin{aligned}
\mathbf{R}_0^d&=(\bar{\mathbf{H}}_0^{\top}\bar{\mathbf{H}}_0+\gamma_d\mathbf{I})^{-1},\\
\mathbf{W}_0^d&=\mathbf{R}_0^d\bar{\mathbf{H}}_0^{\top}\mathbf{D}_0.
\end{aligned}
\end{equation}
The router and activity classifiers therefore use different feature spaces, target labels, and analytic states.

\subsection{Incremental Stage Training}
At stage $n\geq1$, only the current activity-domain pairs $\mathcal{E}_n$ contribute training samples. Define the active-domain set as $\mathcal{S}_n^{\mathrm{act}}=\{s\in\mathcal{S}_n:M_{n,s}>0\}$. Under partial coverage, an existing domain need not receive samples of every newly introduced activity. Algorithm~\ref{alg:glsense-overall} therefore processes only the domains in $\mathcal{S}_n^{\mathrm{act}}$ when fitting activity experts.

Before fitting, existing activity classifiers gain $|\Delta\mathcal{Y}_n|$ output columns, and the router gains $|\Delta\mathcal{S}_n|$ columns:
\begin{equation}
\label{eq:output-expansion}
\begin{aligned}
\widetilde{\mathbf{W}}_{n-1,s}^{a}
&=[\mathbf{W}_{n-1,s}^{a}\ \ \mathbf{0}_{L_s\times|\Delta\mathcal{Y}_n|}],\\
\widetilde{\mathbf{W}}_{n-1}^{d}
&=[\mathbf{W}_{n-1}^{d}\ \ \mathbf{0}_{\bar{L}\times|\Delta\mathcal{S}_n|}].
\end{aligned}
\end{equation}
Here, $\mathbf{0}$ denotes a zero matrix of the indicated shape. A zero-width block leaves the matrix unchanged. This expansion adds outputs while retaining all existing columns. The inverse covariance matrices do not grow when only output labels are added, since their sizes depend on the fixed projection dimensions.

\subsubsection{New Domain Incremental Learning}
For every $s'\in\Delta\mathcal{S}_n$, we collect its current features and targets $(\mathbf{Z}_{n,s'},\mathbf{Y}_{n,s'})$. RTAP constructs $\mathbf{U}_{s'}$ using only these available samples, and (\ref{eq:action-expansion}) produces $\mathbf{H}_{n,s'}$. The new expert is initialized by (\ref{eq:action-initialization}) with stage $0$ replaced by $n$ and domain $s$ replaced by $s'$. Its target matrix includes all current activity columns, although some activity-domain pairs may be absent. Subsequent stages reuse this projection without reconstructing it.

The shared router is updated using all current-stage samples and their domain targets, with $\bar{\mathbf{H}}_n$ from (\ref{eq:router-expansion}). Its inverse covariance and classifier become
\begin{equation}
\label{eq:new-domain-memory}
\begin{aligned}
\mathbf{R}_n^d
&=\mathbf{R}_{n-1}^d-\mathbf{R}_{n-1}^d\bar{\mathbf{H}}_n^{\top}\\
&\quad\cdot(\mathbf{I}+\bar{\mathbf{H}}_n\mathbf{R}_{n-1}^d\bar{\mathbf{H}}_n^{\top})^{-1}
\bar{\mathbf{H}}_n\mathbf{R}_{n-1}^d,
\end{aligned}
\end{equation}
and
\begin{equation}
\label{eq:new-domain-weight}
\begin{aligned}
\mathbf{W}_n^d&=\widetilde{\mathbf{W}}_{n-1}^d\\
&\quad+\mathbf{R}_n^d\bar{\mathbf{H}}_n^{\top}
(\mathbf{D}_n-\bar{\mathbf{H}}_n\widetilde{\mathbf{W}}_{n-1}^d).
\end{aligned}
\end{equation}
These updates run at every incremental stage, including stages without new domains. Thus, the router continues learning from the current data even when its output dimension is unchanged.

\subsubsection{New Activity Incremental Learning}
Existing experts retain their RTAP projections. For each represented existing domain $s\in\mathcal{S}_n^{\mathrm{act}}\setminus\Delta\mathcal{S}_n$, we compute $\mathbf{H}_{n,s}$ by (\ref{eq:action-expansion}) and update its analytic states as
\begin{equation}
\label{eq:new-class-memory}
\begin{aligned}
\mathbf{R}_{n,s}^a
&=\mathbf{R}_{n-1,s}^a-\mathbf{R}_{n-1,s}^a\mathbf{H}_{n,s}^{\top}\\
&\quad\cdot(\mathbf{I}+\mathbf{H}_{n,s}\mathbf{R}_{n-1,s}^a\mathbf{H}_{n,s}^{\top})^{-1}
\mathbf{H}_{n,s}\mathbf{R}_{n-1,s}^a.
\end{aligned}
\end{equation}
\begin{equation}
\label{eq:new-class-weight}
\begin{aligned}
\mathbf{W}_{n,s}^a&=\widetilde{\mathbf{W}}_{n-1,s}^a\\
&\quad+\mathbf{R}_{n,s}^a\mathbf{H}_{n,s}^{\top}
(\mathbf{Y}_{n,s}-\mathbf{H}_{n,s}\widetilde{\mathbf{W}}_{n-1,s}^a).
\end{aligned}
\end{equation}
If an existing domain has no current samples, its inverse covariance remains unchanged and its classifier is only zero-padded when new activity outputs are needed. When activities and domains arrive together, new domains follow the initialization branch and represented existing domains follow the update branch. Each current sample contributes once to its corresponding expert and once to the shared router. This procedure avoids duplicate fitting and does not require historical raw samples.

\begin{algorithm}[!t]
\small
\DontPrintSemicolon
\SetAlgoNoEnd
\SetKwInput{KwIn}{Input}
\SetKwInput{KwOut}{Output}
\SetCommentSty{texttt}
\SetArgSty{textnormal}
\SetInd{0.4em}{0.8em}
\caption{Overall Pipeline of GLSense}
\label{alg:glsense-overall}
\KwIn{Training stream $\{D_n^{\mathrm{train}}\}_{n=0}^{N}$, test input $x$, projection sizes and RTAP settings, ridge coefficients $\gamma_a,\gamma_d$}
\KwOut{Backbone $\phi_{\Theta}$, domain router $(\bar{\mathbf{U}},\mathbf{R}_N^d,\mathbf{W}_N^d)$, domain-specific experts $\{(\mathbf{U}_s,\mathbf{R}_{N,s}^a,\mathbf{W}_{N,s}^a)\}_{s\in\mathcal{S}_N}$, and predicted activity $\hat{y}$}
\BlankLine
\tcp{Model Training}
Randomly initialize the shared projection $\bar{\mathbf{U}}\in\mathbb{R}^{d\times\bar{L}}$ once\;
\For{$n=0,\ldots,N$}{
    \If{$n=0$}{
        Train $\phi_{\Theta}$ on $D_0^{\mathrm{train}}$, then freeze it\;
    }
    Extract embeddings: $\mathbf{Z}_n\leftarrow\phi_{\Theta}(\mathbf{X}_n)$\;
    \If{$n>0$}{
        Zero-pad existing action and router weights using (\ref{eq:output-expansion})\;
    }
    \For{each active domain $s\in\mathcal{S}_n^{\mathrm{act}}$}{
        Collect $(\mathbf{Z}_{n,s},\mathbf{Y}_{n,s})$\;
        \eIf{$s\in\Delta\mathcal{S}_n$}{
            Construct projection: $\mathbf{U}_s\leftarrow\mathrm{RTAP}(\mathbf{Z}_{n,s},\mathbf{Y}_{n,s})$\;
            Expand features: $\mathbf{H}_{n,s}\leftarrow\mathrm{sigmoid}(\mathbf{Z}_{n,s}\mathbf{U}_s)$\;
            Initialize $(\mathbf{R}_{n,s}^{a},\mathbf{W}_{n,s}^{a})$ using (\ref{eq:action-initialization})\;
        }{
            Expand features using the fixed $\mathbf{U}_s$:\\
            $\mathbf{H}_{n,s}\leftarrow\mathrm{sigmoid}(\mathbf{Z}_{n,s}\mathbf{U}_s)$\;
            Update $(\mathbf{R}_{n,s}^{a},\mathbf{W}_{n,s}^{a})$ using (\ref{eq:new-class-memory}) and~(\ref{eq:new-class-weight})\;
        }
    }
    Expand router features: $\bar{\mathbf{H}}_n\leftarrow\mathrm{ReLU}(\mathbf{Z}_n\bar{\mathbf{U}})$\;
    \eIf{$n=0$}{
        Initialize $(\mathbf{R}_0^{d},\mathbf{W}_0^{d})$ using (\ref{eq:router-initialization})\;
    }{
        Update $(\mathbf{R}_n^{d},\mathbf{W}_n^{d})$ using (\ref{eq:new-domain-memory}) and~(\ref{eq:new-domain-weight})\;
    }
}
\BlankLine
\tcp{Model Inference after Stage $N$}
Extract embedding: $\mathbf{z}\leftarrow\phi_{\Theta}(x)$\;
Predict domain:\\
$\hat{s}\leftarrow\arg\max_{s\in\mathcal{S}_N}[\mathrm{ReLU}(\mathbf{z}\bar{\mathbf{U}})\mathbf{W}_N^{d}]_s$\;
Expand features: $\mathbf{h}_{\hat{s}}\leftarrow\mathrm{sigmoid}(\mathbf{z}\mathbf{U}_{\hat{s}})$\;
Select observed activities:\\
$\mathcal{C}_{N,\hat{s}}\leftarrow\{c\in\mathcal{Y}_N:(c,\hat{s})\in\mathcal{O}_N\}$\;
Predict activity: $\hat{y}\leftarrow\arg\max_{c\in\mathcal{C}_{N,\hat{s}}}[\mathbf{h}_{\hat{s}}\mathbf{W}_{N,\hat{s}}^{a}]_c$\;
\Return{trained model and $\hat{y}$}\;
\end{algorithm}

\subsection{Inference}
After stage $n$, the input is a sensing sample $x$ without an activity or domain label. The backbone produces $\mathbf{z}=\phi_{\Theta}(x)$, and the shared expansion gives the router feature $\bar{\mathbf{h}}=\mathrm{ReLU}(\mathbf{z}\bar{\mathbf{U}})$. The predicted domain is
\begin{equation}
\label{eq:domain-prediction}
\hat{s}=\arg\max_{s\in\mathcal{S}_n}
[\bar{\mathbf{h}}\mathbf{W}_n^d]_s,
\end{equation}
where $[\cdot]_s$ denotes the score associated with domain $s$. Only the selected expert processes the sample, yielding $\mathbf{h}_{\hat{s}}=\mathrm{sigmoid}(\mathbf{z}\mathbf{U}_{\hat{s}})$.

For the observed-pair evaluation defined in the problem statement, let
\begin{equation}
\label{eq:observed-activities}
\mathcal{C}_{n,s}=\{c\in\mathcal{Y}_n:(c,s)\in\mathcal{O}_n\}
\end{equation}
be the activities with training samples observed in domain $s$ by stage $n$. The activity prediction is
\begin{equation}
\label{eq:activity-prediction}
\hat{y}=\arg\max_{c\in\mathcal{C}_{n,\hat{s}}}
[\mathbf{h}_{\hat{s}}\mathbf{W}_{n,\hat{s}}^{a}]_c,
\end{equation}
where $[\cdot]_c$ denotes the score for activity $c$. Under full coverage, $\mathcal{C}_{n,s}=\mathcal{Y}_n$, and the prediction considers all observed activities.

\FloatBarrier

%% file: sections/experiments.tex
\section{Experiments}
\subsection{Experimental Settings}
\subsubsection{Datasets and Task Settings}
We evaluate GLSense on two public WiFi sensing datasets, XRF55~\cite{wang2024xrf55} and Wiar~\cite{guo2019wiar}. XRF55 contains 55 activities performed by 31 volunteers across four scenes. We consider a cross-user setting using the Scene~1 subset with 30 users and 33,000 samples, where each user defines a domain, and a cross-user-scene setting with 16 user-scene domains and 17,600 samples. Wiar contains 16 activities performed by seven users and 3,360 samples, with each user treated as a domain. All samples are split into training and testing sets at a ratio of 7:3. We evaluate GLSense under two incremental settings for each evaluation scenario. Setting~I learns all classes before introducing the remaining domains, while Setting~II includes activity-only, domain-only, and simultaneous activity-domain increments to simulate more complex evolution patterns. Table~\ref{tab:task-settings} lists the six task schedules. Here, $|\mathcal{Y}_n|$ and $|\mathcal{S}_n|$ are the cumulative numbers of activities and domains available after stage $n$, respectively, and the first entry corresponds to the base stage ($n=0$). An increase in only one sequence indicates an activity-only or domain-only increment, whereas increases in both sequences indicate a simultaneous activity-domain increment. U and US denote settings in which different users and different user--scene pairs are treated as distinct domains, respectively.

\begin{table}[!t]
\caption{Cumulative numbers of activities and domains from the base stage ($n=0$) to the final stage. I and II denote the two incremental schedules.}
\label{tab:task-settings}
\centering
\scriptsize
\setlength{\tabcolsep}{2pt}
\renewcommand{\arraystretch}{1.05}
\begin{tabular}{@{}p{0.18\columnwidth}p{0.43\columnwidth}p{0.31\columnwidth}@{}}
\toprule
Setting & $|\mathcal{Y}_n|$ & $|\mathcal{S}_n|$ \\
\midrule
XRF55-U (I) & 25, 35, 45, 55,\newline 55, 55, 55, 55 & 10, 10, 10, 10, 15, 20, 25, 30 \\
XRF55-U (II) & 25, 30, 30, 35, 40,\newline 40, 45, 50, 50, 55 & 10, 10, 14, 17, 17, 21, 24, 24, 27, 30 \\
XRF55-US (I) & 25, 35, 45, 55, 55, 55, 55 & 8, 8, 8, 8, 10, 13, 16 \\
XRF55-US (II) & 25, 35, 35, 45, 50, 50, 55 & 8, 8, 10, 10, 13, 16, 16 \\
Wiar-U (I) & 8, 10, 12, 14, 16, 16, 16 & 3, 3, 3, 3, 3, 5, 7 \\
Wiar-U (II) & 8, 10, 10, 12, 14, 14, 16 & 3, 3, 4, 5, 5, 6, 7 \\
\bottomrule
\end{tabular}
\end{table}

\begin{figure}[!t]
    \centering
    \includegraphics[width=\columnwidth,pagebox=cropbox]{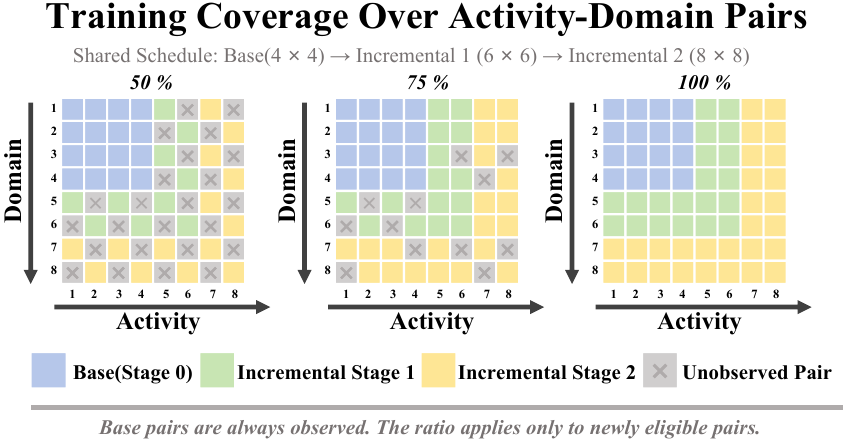}
    \caption{Illustration of 50\%, 75\%, and 100\% training pair coverage (left to right). Columns denote activities and rows denote domains. Blue, green, and yellow cells indicate pairs first observed at the base stage and the two incremental stages, respectively. Crossed cells are never observed in training. The base block is fully observed in all cases. The ratios apply to newly eligible pairs after the base stage, rather than to all cells in the final matrix. This is an illustrative example rather than an exact experimental task schedule.}
    \label{fig:training-coverage}
\end{figure}

In real-world deployments, collecting training data for all activities across all domains can be impractical, as described in Section~\ref{sec:problem-statement}. We therefore evaluate each schedule at three nominal pair coverage levels: 50\%, 75\%, and 100\%. All pairs in the base stage are observed. At subsequent stages, the nominal ratio controls the selection of newly eligible pairs, with 100\% corresponding to full coverage. Selected pairs contribute all their training samples, while unselected pairs remain unobserved throughout the sequence. We keep the activity and domain arrival schedules fixed across coverage levels, allowing us to examine the effect of missing activity-domain combinations under identical task schedules. Figure~\ref{fig:training-coverage} illustrates this protocol using activity-domain matrices, with activities as columns and domains as rows. The three conditions share the fully observed base block and subsequent activity-domain expansion. Lower coverage introduces holes in the incremental regions, representing pairs excluded from training. The example highlights how identical activity and domain schedules can yield different pair coverage.

\begin{table*}[!t]
\caption{Results at nominal pair sampling ratios of 50\%, 75\%, and 100\% (full coverage). Results are averaged over three seeds. The base stage is fully covered. Domains are users for XRF55-U and Wiar-U, and user--scene pairs for XRF55-US. $\bar{A}$: average incremental accuracy (\%, $\uparrow$). AF: final average forgetting on fixed first-exposure test cohorts (pp, $\downarrow$). Bold/underlined: best/second-best.}
\label{tab:main_results}
\centering
\footnotesize
\renewcommand{\arraystretch}{0.94}
\setlength{\tabcolsep}{2.4pt}
\setlength{\aboverulesep}{1.25pt}
\setlength{\belowrulesep}{1.25pt}
\begin{tabular*}{\textwidth}{@{\extracolsep{\fill}}l c *{12}{r}@{}}
\toprule
\multirow{3}{*}{\textbf{Method}} & \multirow{3}{*}{\shortstack{Replay\\free}} & \multicolumn{4}{c}{\textbf{50\%}} & \multicolumn{4}{c}{\textbf{75\%}} & \multicolumn{4}{c}{\textbf{100\%}} \\
\cmidrule(lr){3-6}\cmidrule(lr){7-10}\cmidrule(lr){11-14}
& & \multicolumn{2}{c}{Setting I} & \multicolumn{2}{c}{Setting II} & \multicolumn{2}{c}{Setting I} & \multicolumn{2}{c}{Setting II} & \multicolumn{2}{c}{Setting I} & \multicolumn{2}{c}{Setting II} \\
\cmidrule(lr){3-4}\cmidrule(lr){5-6}\cmidrule(lr){7-8}\cmidrule(lr){9-10}\cmidrule(lr){11-12}\cmidrule(lr){13-14}
& & \multicolumn{1}{c}{$\bar{A}\!\uparrow$} & \multicolumn{1}{c}{$\mathrm{AF}\!\downarrow$} & \multicolumn{1}{c}{$\bar{A}\!\uparrow$} & \multicolumn{1}{c}{$\mathrm{AF}\!\downarrow$} & \multicolumn{1}{c}{$\bar{A}\!\uparrow$} & \multicolumn{1}{c}{$\mathrm{AF}\!\downarrow$} & \multicolumn{1}{c}{$\bar{A}\!\uparrow$} & \multicolumn{1}{c}{$\mathrm{AF}\!\downarrow$} & \multicolumn{1}{c}{$\bar{A}\!\uparrow$} & \multicolumn{1}{c}{$\mathrm{AF}\!\downarrow$} & \multicolumn{1}{c}{$\bar{A}\!\uparrow$} & \multicolumn{1}{c}{$\mathrm{AF}\!\downarrow$} \\
\midrule
\multicolumn{14}{c}{\textbf{XRF55-U}} \\
\cmidrule(lr){1-14}
iCaRL~\cite{rebuffi2017icarl} & $\times$ & 77.58 & 10.22 & 80.18 & 12.87 & 77.07 & 18.18 & 76.22 & 12.24 & 75.05 & 16.18 & 74.73 & 15.51 \\
DER~\cite{yan2021dynamically} & $\times$ & 84.74 & 13.80 & 87.39 & 12.33 & 84.97 & 14.01 & 84.08 & 13.70 & 84.64 & 12.55 & 84.11 & 11.18 \\
CCS~\cite{fu2024ccs} & $\times$ & 83.70 & 10.07 & 81.93 & 15.70 & 80.88 & 11.74 & 78.61 & 17.34 & 78.81 & 12.64 & 77.02 & 17.54 \\
CAREC~\cite{zhang2025carec} & $\times$ & 84.39 & 14.20 & 87.23 & 13.90 & 85.56 & 17.41 & 83.62 & 16.10 & 85.31 & 14.13 & 83.38 & 17.00 \\
Finetune & $\surd$ & 26.18 & 89.73 & 21.41 & 91.94 & 29.10 & 89.45 & 22.82 & 86.84 & 30.33 & 85.98 & 24.76 & 87.97 \\
DSAL~\cite{zhuang2024ds} & $\surd$ & 87.08 & 3.13 & 86.66 & 3.35 & 85.92 & 3.41 & 84.18 & 3.49 & 83.87 & 2.80 & 82.27 & 4.15 \\
KLDA~\cite{momeni2025continual} & $\surd$ & 69.36 & 23.20 & 65.37 & 16.18 & 63.02 & 22.88 & 58.67 & 15.53 & 57.46 & 20.40 & 53.04 & 15.47 \\
LoRanPAC~\cite{Peng-ICLR2025} & $\surd$ & 88.23 & 2.02 & 88.86 & 3.29 & 86.45 & 3.28 & 85.98 & 4.28 & 84.18 & 4.00 & 83.61 & 5.41 \\
AnaCP~\cite{momeni2026anacp} & $\surd$ & 80.94 & 14.49 & 79.54 & 12.45 & 75.40 & 19.03 & 72.37 & 14.43 & 70.12 & 22.72 & 67.45 & 15.74 \\
SCL-MGSM~\cite{li2026enhancing} & $\surd$ & 86.84 & 2.89 & 87.02 & 3.90 & 84.60 & 3.29 & 83.54 & 4.18 & 81.84 & 3.65 & 81.00 & 5.15 \\
ILSense~\cite{11721429} & $\surd$ & 88.11 & 1.67 & 88.51 & \underline{2.57} & 86.27 & \underline{2.03} & 86.18 & 3.07 & 84.24 & 2.91 & 83.98 & 3.91 \\
\textbf{GLSense ($L_s^{\max}=1{,}024$)} & $\surd$ & \underline{89.39} & \underline{1.60} & \underline{89.80} & 2.61 & \underline{87.78} & 2.08 & \underline{87.68} & \underline{2.92} & \underline{85.91} & \underline{2.29} & \underline{85.62} & \underline{3.45} \\
\textbf{GLSense ($L_s^{\max}=2{,}048$)} & $\surd$ & \textbf{89.82} & \textbf{1.14} & \textbf{90.33} & \textbf{1.98} & \textbf{88.43} & \textbf{1.44} & \textbf{88.29} & \textbf{2.05} & \textbf{86.92} & \textbf{1.65} & \textbf{86.47} & \textbf{2.95} \\
\midrule
\multicolumn{14}{c}{\textbf{XRF55-US}} \\
\cmidrule(lr){1-14}
iCaRL~\cite{rebuffi2017icarl} & $\times$ & 73.58 & 23.08 & 73.53 & 26.49 & 73.03 & 28.73 & 71.94 & 24.34 & 69.26 & 26.36 & 66.98 & 24.51 \\
DER~\cite{yan2021dynamically} & $\times$ & 82.62 & 22.06 & 82.33 & 15.88 & 81.05 & 22.10 & 81.03 & 17.50 & 79.07 & 25.39 & 77.76 & 16.68 \\
CCS~\cite{fu2024ccs} & $\times$ & 77.54 & 22.69 & 75.87 & 26.13 & 74.54 & 25.66 & 73.52 & 25.89 & 72.13 & 26.19 & 70.88 & 22.75 \\
CAREC~\cite{zhang2025carec} & $\times$ & 80.19 & 19.87 & 79.96 & 21.66 & 80.27 & 19.74 & 79.16 & 22.99 & 76.25 & 26.02 & 73.09 & 26.80 \\
Finetune & $\surd$ & 25.82 & 90.72 & 25.59 & 92.52 & 28.53 & 88.98 & 28.25 & 91.86 & 30.07 & 86.75 & 30.17 & 90.21 \\
DSAL~\cite{zhuang2024ds} & $\surd$ & 85.85 & 7.28 & 84.29 & 4.91 & 82.81 & 7.44 & 81.41 & 5.55 & 80.73 & 4.96 & 79.21 & 4.08 \\
KLDA~\cite{momeni2025continual} & $\surd$ & 74.69 & 17.71 & 71.54 & 14.66 & 68.67 & 19.11 & 64.92 & 15.65 & 63.16 & 17.94 & 59.62 & 14.44 \\
LoRanPAC~\cite{Peng-ICLR2025} & $\surd$ & 87.61 & 2.78 & 86.74 & 2.82 & 85.02 & 3.08 & 84.39 & 3.97 & 82.64 & 3.54 & 81.87 & 4.93 \\
AnaCP~\cite{momeni2026anacp} & $\surd$ & 82.84 & 7.47 & 81.80 & 6.14 & 79.12 & 10.09 & 77.34 & 9.43 & 75.34 & 9.83 & 72.79 & 9.09 \\
SCL-MGSM~\cite{li2026enhancing} & $\surd$ & 85.74 & 2.64 & 84.76 & 2.65 & 83.01 & 3.58 & 82.43 & 3.08 & 80.64 & 3.31 & 79.69 & 3.56 \\
ILSense~\cite{11721429} & $\surd$ & 88.27 & 1.37 & \underline{87.91} & 1.89 & 86.34 & 1.66 & 86.18 & 1.84 & 84.56 & 1.95 & 84.48 & 2.67 \\
\textbf{GLSense ($L_s^{\max}=1{,}024$)} & $\surd$ & \underline{88.52} & \underline{0.79} & 87.70 & \textbf{1.63} & \underline{86.67} & \underline{1.19} & \underline{86.57} & \underline{1.67} & \underline{85.08} & \underline{1.27} & \underline{84.79} & \underline{2.32} \\
\textbf{GLSense ($L_s^{\max}=2{,}048$)} & $\surd$ & \textbf{88.59} & \textbf{0.68} & \textbf{88.01} & \underline{1.83} & \textbf{87.04} & \textbf{1.01} & \textbf{86.90} & \textbf{1.55} & \textbf{85.53} & \textbf{1.14} & \textbf{85.36} & \textbf{2.21} \\
\midrule
\multicolumn{14}{c}{\textbf{Wiar-U}} \\
\cmidrule(lr){1-14}
iCaRL~\cite{rebuffi2017icarl} & $\times$ & 72.65 & 24.21 & 70.55 & 26.85 & 63.71 & 18.03 & 65.15 & 21.35 & 74.04 & 21.30 & 73.40 & 26.38 \\
DER~\cite{yan2021dynamically} & $\times$ & 80.97 & 26.26 & 78.95 & 39.86 & 79.47 & 19.14 & 73.86 & 25.31 & 78.30 & 32.99 & 75.14 & 39.12 \\
CCS~\cite{fu2024ccs} & $\times$ & 74.34 & 21.90 & 75.50 & 23.06 & 74.48 & 11.50 & 73.91 & 20.85 & 78.28 & 16.81 & 76.76 & 22.90 \\
CAREC~\cite{zhang2025carec} & $\times$ & 81.12 & 22.61 & 80.06 & 27.45 & 77.28 & 17.82 & 71.48 & 35.89 & 79.48 & 22.54 & 78.74 & 21.61 \\
Finetune & $\surd$ & 23.05 & 83.37 & 26.39 & 91.07 & 23.08 & 75.26 & 30.27 & 92.42 & 22.48 & 71.01 & 31.91 & 90.22 \\
DSAL~\cite{zhuang2024ds} & $\surd$ & 87.34 & 1.23 & 87.91 & 3.15 & 86.79 & 3.27 & 88.05 & 11.06 & 85.41 & 4.95 & 87.68 & 4.02 \\
KLDA~\cite{momeni2025continual} & $\surd$ & 84.21 & 30.79 & 84.54 & 16.68 & 80.24 & 25.80 & 80.76 & 14.53 & 76.73 & 26.74 & 76.04 & 22.33 \\
LoRanPAC~\cite{Peng-ICLR2025} & $\surd$ & 87.77 & 1.95 & 87.97 & 2.52 & 87.20 & 3.96 & 88.36 & 2.60 & 86.02 & 4.24 & 88.00 & 3.69 \\
AnaCP~\cite{momeni2026anacp} & $\surd$ & 82.86 & 5.07 & 85.58 & 6.99 & 81.12 & 8.10 & 83.68 & 8.92 & 79.16 & 11.29 & 81.73 & 13.71 \\
SCL-MGSM~\cite{li2026enhancing} & $\surd$ & 85.58 & 2.67 & 85.67 & 6.74 & 83.84 & 3.40 & 85.58 & 4.67 & 82.03 & 4.48 & 84.84 & 4.87 \\
ILSense~\cite{11721429} & $\surd$ & \textbf{89.91} & 2.47 & \underline{89.80} & \underline{1.69} & 88.87 & 1.93 & 89.20 & \underline{2.30} & \underline{87.58} & 2.12 & 89.42 & 2.68 \\
\textbf{GLSense ($L_s^{\max}=1{,}024$)} & $\surd$ & 89.46 & \underline{1.03} & 89.63 & \textbf{1.50} & \underline{88.93} & \underline{1.59} & \underline{89.47} & \textbf{1.76} & 87.49 & \underline{1.44} & \underline{89.72} & \textbf{1.94} \\
\textbf{GLSense ($L_s^{\max}=2{,}048$)} & $\surd$ & \underline{89.65} & \textbf{0.57} & \textbf{90.27} & 2.22 & \textbf{89.34} & \textbf{1.23} & \textbf{89.86} & 2.48 & \textbf{87.79} & \textbf{1.41} & \textbf{89.87} & \underline{2.05} \\
\bottomrule
\end{tabular*}
\end{table*}

\subsubsection{Evaluation Metrics}
Let $A_n$ denote the classification accuracy after stage $n$ on all activity-domain pairs observed in training up to that stage, where $n=0$ is the base stage and $N$ is the final stage. We report the average incremental accuracy, $\bar{A}=\frac{1}{N+1}\sum_{n=0}^{N}A_n$, to measure overall continual learning performance. To quantify forgetting, we group test samples into fixed cohorts according to the stage at which their activity-domain pairs are first observed in training. Let $a_{i,n}$ denote the accuracy after stage $n$ on the cohort first introduced at stage $i$. We report the final average forgetting as \mbox{$\mathrm{AF}=\frac{1}{|\mathcal{I}|}\sum_{i\in\mathcal{I}}(\max_{i\leq k\leq N}a_{i,k}-a_{i,N})$}, where $\mathcal{I}$ contains the nonempty cohorts introduced before the final stage. Thus, AF measures the mean drop from each cohort's highest accuracy to its final accuracy, including the base-stage cohort and excluding the final-stage cohort. Higher $\bar{A}$ and lower AF indicate better performance. We report $\bar{A}$ in percent and AF in percentage points.

\subsubsection{Implementation Details}
All experiments are implemented in PyTorch and conducted on an NVIDIA A6000 GPU. For GLSense, we use a 1D U-Net~\cite{wang2023u} as the backbone and train it for 160 epochs with a batch size of 128. We employ SGD with an initial learning rate of 0.1 and a MultiStep decay schedule, reducing the learning rate by a factor of 0.1 at epochs 120 and 140. We use a weight decay of $5\times10^{-4}$.

\subsection{Main Results}

\subsubsection{Baselines}
We compare GLSense with eleven baselines, comprising four replay-based methods and seven replay-free methods. The replay-based methods are iCaRL~\cite{rebuffi2017icarl}, DER~\cite{yan2021dynamically}, CCS~\cite{fu2024ccs}, and CAREC~\cite{zhang2025carec}. The replay-free methods are Finetune, DSAL~\cite{zhuang2024ds}, KLDA~\cite{momeni2025continual}, AnaCP~\cite{momeni2026anacp}, LoRanPAC~\cite{Peng-ICLR2025}, SCL-MGSM~\cite{li2026enhancing}, and ILSense~\cite{11721429}. For replay-based methods, we retain two samples for each observed activity-domain pair. Under 100\% coverage, this yields final replay memories of 3,300, 1,760, and 224 samples for XRF55-U, XRF55-US, and Wiar-U, respectively. Under partial coverage, the replay memory scales with the number of observed pairs.

Larger projection dimensions generally increase representational capacity and tend to improve classification performance. To promote a fair comparison, we account for GLSense's use of multiple domain-specific projection layers when allocating projection dimensions. For replay-free baselines that expand the feature space through a projection layer, we use a dimension of 8,192. For GLSense, we use $L_s^{\max}=1{,}024$ as the default per-domain projection limit and also report $L_s^{\max}=2{,}048$ to examine the effect of increased capacity. These smaller per-domain dimensions account for the accumulation of projection layers across domains and limit the capacity advantage that could otherwise arise from the multi-expert design. The training-time and storage efficiency of both configurations is analyzed in Section~\ref{sec:efficiency}.

\subsubsection{Comparison with Baselines}
Table~\ref{tab:main_results} shows that GLSense achieves competitive average incremental accuracy across the evaluated datasets, settings, and pair coverage levels, achieving the highest accuracy in all six XRF55-U configurations. For example, on XRF55-US under Setting~II with 100\% pair coverage, GLSense achieves a $\bar{A}$ of 84.79\%, compared with 84.48\% for ILSense and 81.87\% for LoRanPAC. Notably, GLSense even outperforms the replay-based methods without storing historical samples. Although AnaCP, KLDA, and SCL-MGSM perform strongly in computer vision, their effectiveness relies on a shared feature space supported by powerful pretrained models. WiFi sensing lacks comparable foundation models, and severe domain shifts separate samples of the same activity into distinct domain-conditioned modes. Global prototypes and shared covariances therefore become less reliable. In contrast, GLSense constructs an independent analytic space for each domain, allowing activity recognition to account for domain-specific variations.

Regarding forgetting, methods based on analytic learning, such as LoRanPAC and ILSense, generally exhibit substantially lower AF than replay-based methods. Their analytic updates retain accumulated statistics, helping preserve previously acquired knowledge without storing historical samples. Although replay-based methods retain past samples, their limited memories cannot fully represent earlier data distributions, leaving them susceptible to substantial forgetting. GLSense further achieves the lowest AF among the compared analytic methods. In the same XRF55-US configuration, its AF is 2.32 percentage points, compared with 2.67 for ILSense and 4.93 for LoRanPAC. This advantage supports our design of constructing an independent expert for each domain. By maintaining activity statistics in separate analytic spaces, GLSense reduces interference between domains as new activities and domains arrive. Domain decomposition thus complements the knowledge retention provided by analytic updates.

\subsubsection{Domain-Routing Accuracy}
Table~\ref{tab:domain-routing} reports the final domain-routing accuracy under Setting~II at 50\%, 75\%, and 100\% pair coverage. Results are averaged over three seeds. GLSense achieves high domain-routing accuracy even under partial coverage. These results corroborate the earlier PAD analysis in Figure~\ref{fig:domain-gap-metrics}(d). Specifically, the high accuracy achieved by a linear RLS classifier provides further empirical support for the linear separability of domains in the shared expanded feature space used by the router. This separability enables reliable selection of domain-specific analytic experts and supports our domain decomposition strategy.

\begingroup
\setlength{\intextsep}{0pt}
\begin{table}[!htbp]
\caption{Final domain-routing accuracy (\%) in Setting II (mean $\pm$ std).}
\label{tab:domain-routing}
\centering
\footnotesize
\renewcommand{\arraystretch}{1.10}
\setlength{\tabcolsep}{5pt}
\begin{tabular}{@{}lccc@{}}
\toprule
Domain & 50\% & 75\% & 100\% \\
\midrule
XRF55-U & $96.06 \pm 0.27$ & $95.90 \pm 0.19$ & $95.61 \pm 0.16$ \\
XRF55-US & $95.82 \pm 0.14$ & $95.69 \pm 0.17$ & $95.44 \pm 0.23$ \\
Wiar-U & $98.99 \pm 0.17$ & $99.05 \pm 0.27$ & $99.11 \pm 0.30$ \\
\bottomrule
\end{tabular}
\end{table}
\endgroup

\subsection{Ablation Study}

\begin{table}[!t]
\caption{Component ablation under 100\% pair coverage in terms of $\bar{A}$ (\%, 3 seeds). DRH denotes domain-routed heads.}
\label{tab:ablation}
\centering
\footnotesize
\renewcommand{\arraystretch}{1.05}
\setlength{\tabcolsep}{2pt}
\begin{tabular*}{\columnwidth}{@{\extracolsep{\fill}}ccc*{6}{c}@{}}
\toprule
\multirow{2}{*}{ACIL~\cite{zhuang2022acil}} & \multicolumn{2}{c}{Modules} & \multicolumn{2}{c}{XRF55-U} & \multicolumn{2}{c}{XRF55-US} & \multicolumn{2}{c}{Wiar-U} \\
\cmidrule(lr){2-3}\cmidrule(lr){4-5}\cmidrule(lr){6-7}\cmidrule(lr){8-9}
& DRH & RTAP & I & II & I & II & I & II \\
\midrule
$\surd$ & $\times$ & $\times$ & 83.41 & 82.00 & 80.62 & 79.08 & 85.46 & 87.72 \\
$\surd$ & $\surd$ & $\times$ & 84.58 & 84.00 & 83.53 & 82.90 & 85.66 & 88.20 \\
$\surd$ & $\times$ & $\surd$ & 85.59 & 85.43 & 84.59 & 84.36 & 86.35 & 87.82 \\
$\surd$ & $\surd$ & $\surd$ & \textbf{85.91} & \textbf{85.62} & \textbf{85.08} & \textbf{84.79} & \textbf{87.49} & \textbf{89.72} \\
\bottomrule
\end{tabular*}
\end{table}

\subsubsection{Ablation of Each Component}
To validate the effectiveness of our domain decomposition strategy and RTAP, we conduct component-wise ablation experiments under 100\% pair coverage in Table~\ref{tab:ablation}. Results are averaged over three seeds. ACIL~\cite{zhuang2022acil} contains a shared random projection layer and a shared RLS action head. Domain-Routed Heads (DRH) assigns each domain an independent RLS action head and uses a domain classifier to route incoming samples, while retaining a shared projection layer. For a fair comparison, the projection dimension is set to 8,192 for ACIL and ACIL + RTAP, and to 1,024 for ACIL + DRH and GLSense. DRH consistently improves ACIL across all settings, demonstrating the benefit of decomposing the classifier space by domain. RTAP alone also improves accuracy, showing the benefit of constructing a task-aligned projection. However, its single shared projection is learned only from the base-stage data and remains fixed thereafter, limiting its ability to accommodate subsequent domain variations. Combining DRH with RTAP achieves the best results across all settings. This combination makes the projection layer and classifier domain-specific, allowing GLSense to construct a task-aligned analytic space.

\subsubsection{Generalizability of DRH}
To evaluate whether DRH generalizes across continual learning methods, we integrate it into DSAL, SCL-MGSM, and AnaCP while retaining their original learning mechanisms. Table~\ref{tab:drh_generalization} reports Settings~I and~II. DRH improves every baseline across all three domain constructions under both incremental settings. The largest gain occurs for AnaCP on XRF55-U under Setting~II, where DRH improves average accuracy by 12.90 percentage points. These results confirm that compact domain-specific decision spaces handle WiFi variations more effectively than one unified space.

\begin{table}[!t]
\caption{DRH-enhanced average accuracy $\bar{A}$ (\%) under Settings I and II. Gains over the original baselines are shown in parentheses.}
\label{tab:drh_generalization}
\centering
\footnotesize
\renewcommand{\arraystretch}{0.95}
\setlength{\tabcolsep}{3.5pt}
\begin{tabular*}{\columnwidth}{@{\extracolsep{\fill}}lccc@{}}
\toprule
Method & XRF55-U & XRF55-US & Wiar-U \\
\midrule
\multicolumn{4}{c}{Setting I} \\
\midrule
DSAL & 83.91 & 80.75 & 85.21 \\
$+$ DRH & \textbf{84.76} {\scriptsize(+0.85)} & \textbf{83.54} {\scriptsize(+2.79)} & \textbf{85.59} {\scriptsize(+0.38)} \\
\addlinespace[1pt]
SCL-MGSM & 81.84 & 80.12 & 82.08 \\
$+$ DRH & \textbf{83.24} {\scriptsize(+1.40)} & \textbf{82.14} {\scriptsize(+2.02)} & \textbf{82.69} {\scriptsize(+0.61)} \\
\addlinespace[1pt]
AnaCP & 70.25 & 75.43 & 79.48 \\
$+$ DRH & \textbf{81.50} {\scriptsize(+11.25)} & \textbf{80.29} {\scriptsize(+4.86)} & \textbf{81.98} {\scriptsize(+2.50)} \\
\midrule
\multicolumn{4}{c}{Setting II} \\
\midrule
DSAL & 82.29 & 79.29 & 87.58 \\
$+$ DRH & \textbf{83.96} {\scriptsize(+1.67)} & \textbf{82.93} {\scriptsize(+3.64)} & \textbf{88.03} {\scriptsize(+0.45)} \\
\addlinespace[1pt]
SCL-MGSM & 81.00 & 79.62 & 85.01 \\
$+$ DRH & \textbf{82.49} {\scriptsize(+1.49)} & \textbf{81.24} {\scriptsize(+1.62)} & \textbf{85.23} {\scriptsize(+0.22)} \\
\addlinespace[1pt]
AnaCP & 67.50 & 72.77 & 81.93 \\
$+$ DRH & \textbf{80.40} {\scriptsize(+12.90)} & \textbf{79.35} {\scriptsize(+6.58)} & \textbf{83.93} {\scriptsize(+2.00)} \\
\bottomrule
\end{tabular*}
\end{table}

\subsection{Further Analysis}

\subsubsection{Further Analysis of DRH}
We examine the performance upper bound under oracle routing and quantify how routing errors affect activity recognition.

\paragraph{Oracle-routing upper bound}
To isolate the accuracy loss caused by imperfect domain routing, we replace the predicted domain with the ground-truth domain only during inference, while keeping all action experts unchanged. As shown in Table~\ref{tab:oracle-routing}, oracle routing improves $\bar{A}$ by only 0.76--1.50 percentage points across all settings. The small gaps show that GLSense operates close to its oracle-routing upper bound.

\begin{table}[!t]
\caption{Average incremental accuracy $\bar{A}$ (\%) under predicted and oracle routing. Gap: oracle gain (pp).}
\label{tab:oracle-routing}
\centering
\footnotesize
\renewcommand{\arraystretch}{1.0}
\setlength{\tabcolsep}{2pt}
\setlength{\aboverulesep}{1.5pt}
\setlength{\belowrulesep}{1.5pt}
\begin{tabular*}{\columnwidth}{@{\extracolsep{\fill}}l*{6}{r}@{}}
\toprule
& \multicolumn{2}{c}{XRF55-U} & \multicolumn{2}{c}{XRF55-US} & \multicolumn{2}{c}{Wiar-U} \\
\cmidrule(lr){2-3}\cmidrule(lr){4-5}\cmidrule(lr){6-7}
Routing & \multicolumn{1}{c}{I} & \multicolumn{1}{c}{II} & \multicolumn{1}{c}{I} & \multicolumn{1}{c}{II} & \multicolumn{1}{c}{I} & \multicolumn{1}{c}{II} \\
\midrule
GLSense & 85.84 & 85.58 & 85.03 & 84.88 & 88.16 & 90.31 \\
Oracle & 87.17 & 87.04 & 86.22 & 86.38 & 89.22 & 91.07 \\
Gap & 1.33 & 1.46 & 1.19 & 1.50 & 1.06 & 0.76 \\
\bottomrule
\end{tabular*}
\end{table}

\begin{figure}[t]
    \centering
    \includegraphics[width=\columnwidth]{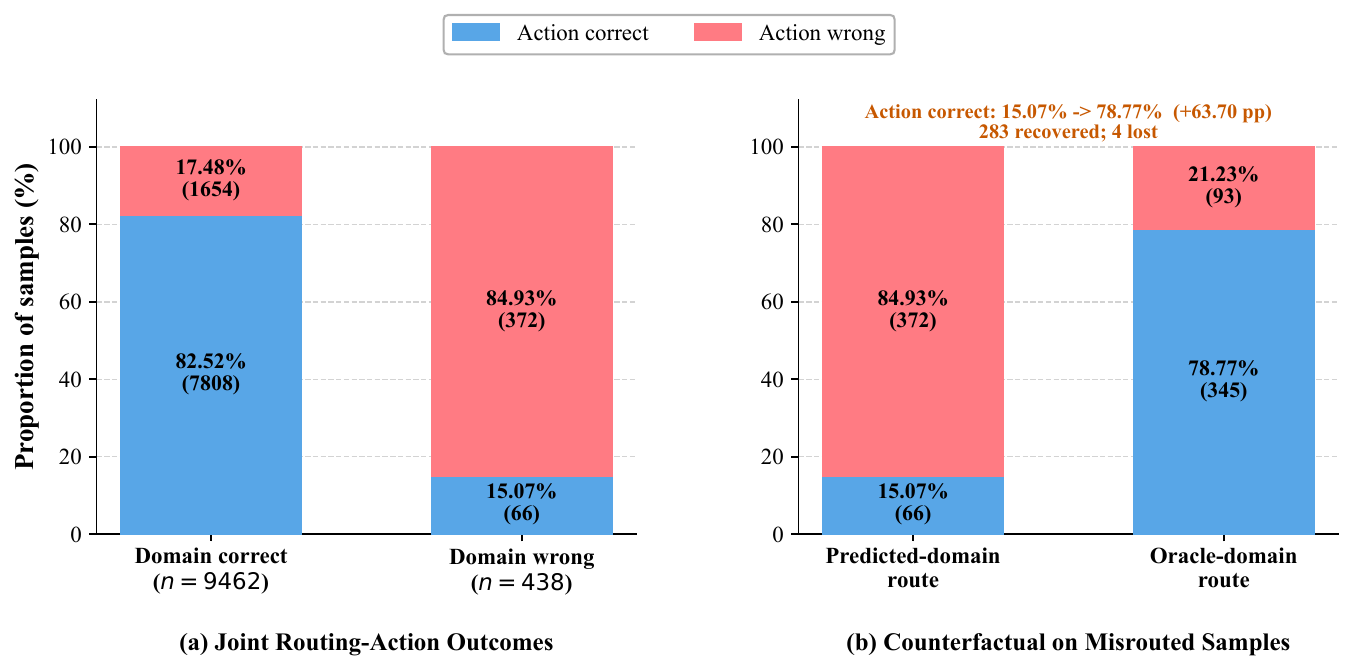}
    \caption{Final-stage routing analysis on XRF55-U (I). (a) Joint outcomes of domain routing and action prediction. (b) Counterfactual action outcomes for misrouted samples when predicted routes are replaced with oracle routes.}
    \label{fig:routing-analysis}
\end{figure}

\paragraph{Routing-error decomposition}
We further analyze all 9,900 test samples at the final stage of XRF55-U (I). Figure~\ref{fig:routing-analysis}(a) shows that the domain classifier routes 9,462 samples correctly, corresponding to a domain accuracy of 95.58\%. Among the 438 misrouted samples, 66 still receive the correct action prediction, indicating that a routing error does not necessarily cause an action error. Figure~\ref{fig:routing-analysis}(b) then replaces the predicted routes of these samples with oracle routes. This counterfactual recovers 283 incorrect predictions while changing only four correct predictions to incorrect ones. Consequently, oracle routing raises final-stage action accuracy from 79.54\% to 82.35\%. These results confirm that the domain router is generally reliable and quantify the remaining improvement available from more accurate routing.

\subsubsection{Analysis of RTAP}
To examine whether RTAP produces a better high-dimensional space, we analyze all 16 domains of XRF55-US (II) under 100\% pair coverage. We compare four representations: frozen backbone embeddings without projection, random projection, residual-guided projection (SCNs), and RTAP. Within-class cosine distance measures intra-class compactness, normalized negative margins characterize decision-boundary violations, and average incremental accuracy $\bar{A}$ measures downstream recognition.

\paragraph{Feature-space metrics}
Let $\mathbf{h}_i^{(s)}$ be the representation of test sample $i$ from domain $s$, with activity label $y_i$. We normalize each representation to $\widehat{\mathbf{h}}_i^{(s)}=\mathbf{h}_i^{(s)}/\|\mathbf{h}_i^{(s)}\|_2$. For activity $c$ in domain $s$, let $n_{s,c}$ be its sample count and $\widehat{\boldsymbol{\mu}}_{s,c}$ the unit-normalized mean of these normalized representations. We measure class compactness by the cosine distance between each sample and its activity centroid within the same domain:
\begin{equation}
\begin{aligned}
\bar{W}&=\frac{1}{S}\sum_{s=1}^{S}\frac{1}{C}\sum_{c=1}^{C}W_{s,c},\\
W_{s,c}&=\frac{1}{n_{s,c}}\sum_{i:y_i=c}
\left(1-\widehat{\mathbf{h}}_i^{(s)\top}\widehat{\boldsymbol{\mu}}_{s,c}\right).
\end{aligned}
\end{equation}
Here, $S$ denotes the number of domains and $C$ denotes the number of activity classes. Equal averaging over activities and domains prevents larger groups from dominating the metric. A smaller $\bar{W}$ indicates more compact activity clusters.

To compare decision boundaries, we fit a separate linear ridge classifier (probe) in each domain using the same fitting procedure and regularization coefficient $\rho$. Given training representations $\mathbf{H}_s$ and one-hot activity labels $\mathbf{Y}_s$, its weights are
\begin{equation}
\mathbf{P}_s=(\mathbf{H}_s^{\top}\mathbf{H}_s+\rho\mathbf{I})^{-1}
\mathbf{H}_s^{\top}\mathbf{Y}_s.
\end{equation}
Within a domain, let $\mathbf{p}_c$ denote the probe weight for activity $c$ and omit the domain superscript for clarity. The normalized multiclass margin is
\begin{equation}
\widetilde{m}_i=\min_{j\ne y_i}
\frac{\mathbf{h}_i^{\top}(\mathbf{p}_{y_i}-\mathbf{p}_j)}
{\|\mathbf{h}_i\|_2\,\|\mathbf{p}_{y_i}-\mathbf{p}_j\|_2}.
\end{equation}
A positive margin means that the correct activity scores higher than every competing activity. A negative margin means that at least one competitor scores higher, indicating a decision-boundary violation. We pool the normalized margins over all domains into $\widetilde{\mathcal{M}}$. To characterize difficult samples, we report $T_5=|Q_{0.05}(\widetilde{\mathcal{M}})|$, the magnitude of the fifth-percentile margin. To characterize the worst case, we report $T_{\min}=|\min\widetilde{\mathcal{M}}|$, the magnitude of the most negative margin. Both underlying statistics are negative for all four representations in this experiment. Smaller $T_5$ and $T_{\min}$ therefore indicate less severe boundary violations in the lower tail and the worst case, respectively.

\begin{figure}[!t]
    \centering
    \includegraphics[width=\columnwidth]{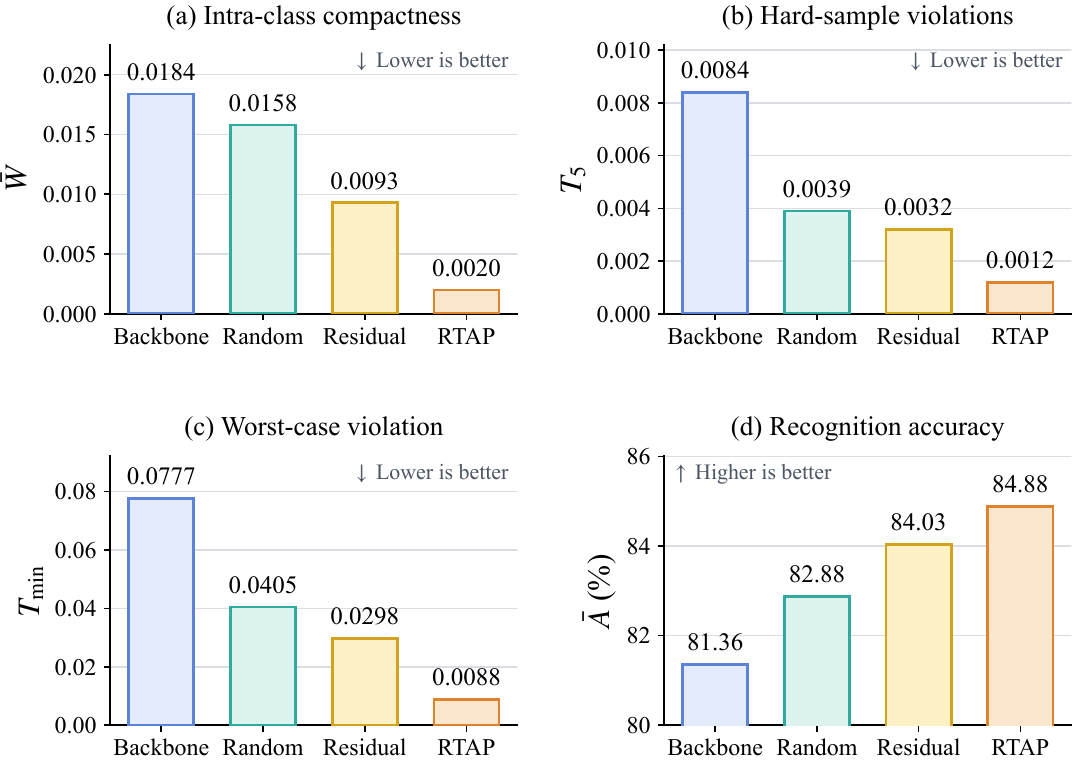}
    \caption{RTAP analysis on XRF55-US (II). (a) Within-class cosine distance $\bar{W}$. (b) Fifth-percentile negative-margin magnitude $T_5$. (c) Worst negative-margin magnitude $T_{\min}$. (d) Average incremental accuracy $\bar{A}$. Lower is better in (a)--(c), and higher is better in (d).}
    \label{fig:rtap_analysis}
\end{figure}

\paragraph{Feature geometry and recognition}
Figure~\ref{fig:rtap_analysis}(a) shows that residual-guided projection reduces within-class cosine distance relative to the backbone and random projection, while RTAP further improves compactness. Label-guided selection favors nodes that organize samples according to activity labels. Scoring candidate responses after ridge residualization further encourages complementarity with the existing projection space and discourages redundant expansion. Figures~\ref{fig:rtap_analysis}(b) and~\ref{fig:rtap_analysis}(c) also show smaller $T_5$ and $T_{\min}$, indicating less severe boundary violations for both hard samples and the worst case. Together with the highest $\bar{A}$ in Figure~\ref{fig:rtap_analysis}(d), these results support the benefit of combining task alignment with complementary projection directions.

\begin{figure*}[!t]
    \centering
    \includegraphics[width=\textwidth]{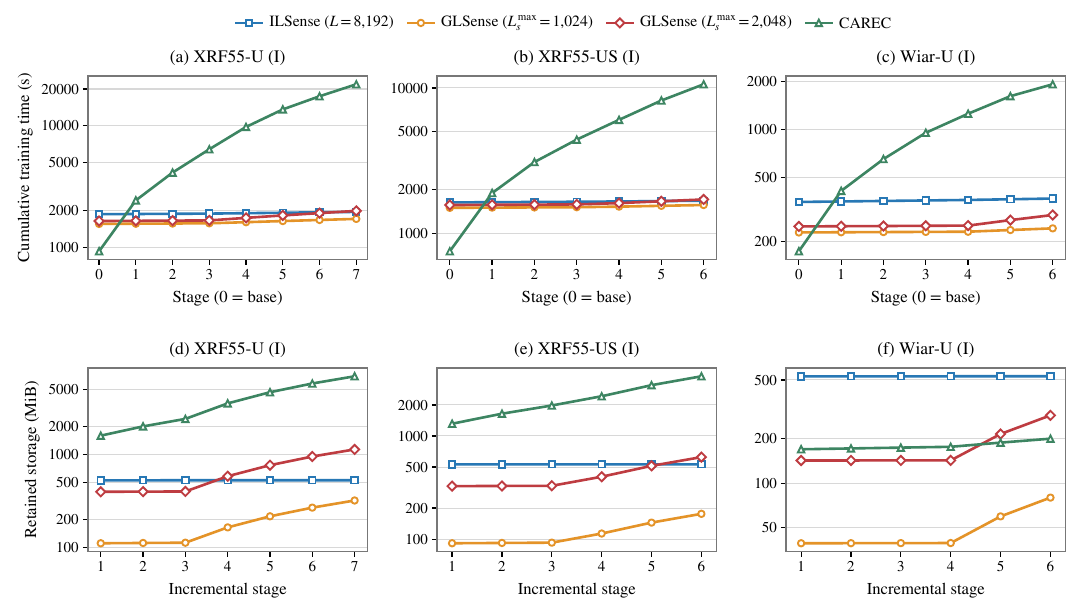}
    \caption{Efficiency under Setting I with 100\% pair coverage. Panels (a)--(c) show cumulative training time including backbone training and base-stage initialization. Stage 0 denotes the base stage. Panels (d)--(f) show retained storage from incremental stage 1 onward, excluding one backbone per method.}
    \label{fig:efficiency_comparison}
\end{figure*}

\begin{figure}[!t]
    \centering
    \includegraphics[width=\columnwidth]{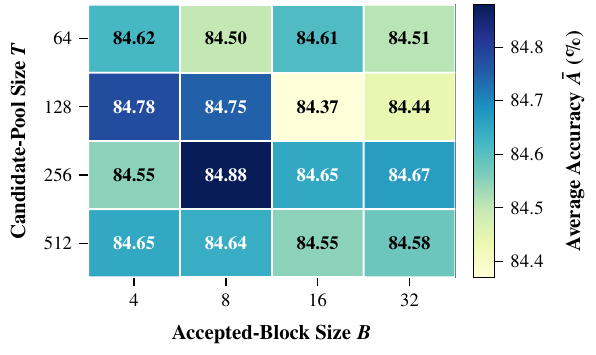}
    \caption{Sensitivity to the RTAP candidate-pool and accepted-block sizes on XRF55-US (II), measured by average incremental accuracy $\bar{A}$.}
    \label{fig:hyperparameter-sensitivity}
\end{figure}

\paragraph{Effect of candidate residualization}
To isolate the effect of candidate residualization, Table~\ref{tab:rtap-residual} compares RTAP with a variant that uses only residual supervision for projection-node selection across six settings. Both use 100\% pair coverage. RTAP consistently achieves higher $\bar{A}$, highlighting the benefit of selecting complementary directions beyond task alignment.

\begin{table}[!t]
\caption{Average incremental accuracy $\bar{A}$ (\%) of residual-guided projection and RTAP.}
\label{tab:rtap-residual}
\centering
\footnotesize
\renewcommand{\arraystretch}{1.0}
\setlength{\tabcolsep}{2pt}
\setlength{\aboverulesep}{1.5pt}
\setlength{\belowrulesep}{1.5pt}
\begin{tabular*}{\columnwidth}{@{\extracolsep{\fill}}l*{6}{r}@{}}
\toprule
& \multicolumn{2}{c}{XRF55-U} & \multicolumn{2}{c}{XRF55-US} & \multicolumn{2}{c}{Wiar-U} \\
\cmidrule(lr){2-3}\cmidrule(lr){4-5}\cmidrule(lr){6-7}
Projection & \multicolumn{1}{c}{I} & \multicolumn{1}{c}{II} & \multicolumn{1}{c}{I} & \multicolumn{1}{c}{II} & \multicolumn{1}{c}{I} & \multicolumn{1}{c}{II} \\
\midrule
Residual & 85.73 & 85.18 & 84.44 & 84.03 & 83.21 & 86.56 \\
RTAP & \textbf{85.84} & \textbf{85.58} & \textbf{85.03} & \textbf{84.88} & \textbf{88.16} & \textbf{90.31} \\
\bottomrule
\end{tabular*}
\end{table}

\subsubsection{Efficiency}
\label{sec:efficiency}
Figure~\ref{fig:efficiency_comparison} compares the training-time and storage efficiency of ILSense, CAREC, and GLSense with 1,024 or 2,048 nodes per projection under full pair coverage. The horizontal axes denote learning stages. The vertical axes in panels (a)--(c) report cumulative training time, including backbone training and base-stage initialization. Panels (d)--(f) report the persistent storage required during continual training, including retained model states and replay samples.

CAREC has the lowest cumulative training time at the base stage. Its trained backbone and neural classifier can directly perform recognition, whereas ILSense and GLSense additionally construct analytic projection layers. During continual learning, however, CAREC repeatedly optimizes its networks through gradient updates with replay and distillation. ILSense and GLSense instead update their classifiers analytically, avoiding iterative gradient-based optimization. Their cumulative training times therefore grow much more slowly and remain substantially below CAREC. Comparing GLSense and ILSense, ILSense generally requires more base-stage training time because it fits a shared 8,192-node projection using all base-stage samples. GLSense fits smaller 1,024- or 2,048-node projections separately on each domain's samples. This difference is consistent with projection-fitting complexity. For a fixed number of training samples, a dense ridge refit with $\ell$ accepted nodes has a dominant cost of $\mathcal{O}(\ell^3)$. As SCN construction proceeds, refitting becomes more expensive, while the shrinking residual can make it harder to identify candidates that provide further improvement. Building one large projection thus incurs increasingly costly late-stage fitting and selection. Domain decomposition keeps both the sample count and projection size smaller within each fit, reducing this initialization burden.

For storage, GLSense and ILSense require far less space than CAREC on XRF55, where CAREC retains auxiliary model states for knowledge distillation together with historical replay samples. The storage of GLSense and ILSense is dominated by the inverse covariance matrices $\mathbf{R}$. For a projection with $L$ nodes, $\mathbf{R}$ contains $L^2$ entries. Considering these matrices alone, one 8,192-node head has the same storage budget as 63 domain experts plus one domain router at 1,024 nodes each, or 15 experts plus one router at 2,048 nodes each. This explains why GLSense ($L_s^{\max}=1{,}024$) uses less storage than ILSense with 30 domains on XRF55-U and 16 domains on XRF55-US, whereas GLSense ($L_s^{\max}=2{,}048$) exceeds ILSense on both constructions. Combining this observation with Table~\ref{tab:main_results}, GLSense ($L_s^{\max}=1{,}024$) also improves $\bar{A}$ under full coverage and Setting~I from 84.24\% to 85.91\% on XRF55-U and from 84.56\% to 85.08\% on XRF55-US. Wiar-U contains only seven domains, so both GLSense configurations require less storage than ILSense. Under full pair coverage, Table~\ref{tab:main_results} shows that GLSense ($L_s^{\max}=1{,}024$) maintains comparable accuracy to ILSense, while GLSense ($L_s^{\max}=2{,}048$) achieves higher $\bar{A}$ in both settings. Thus, the smaller number of domains allows even the larger GLSense configuration to improve accuracy over ILSense while using less storage. CAREC also benefits from a smaller replay set on Wiar-U, but GLSense ($L_s^{\max}=1{,}024$) still has the lowest storage footprint among the compared methods. Overall, GLSense with compact domain-specific projections achieves comparable recognition accuracy to CAREC and ILSense while achieving greater training-time and storage efficiency.

\subsubsection{Hyperparameter Sensitivity}
We examine the RTAP candidate-pool size $T$ and accepted-block size $B$ on XRF55-US (II) using average incremental accuracy $\bar{A}$. The parameter $T$ determines how many candidate nodes are evaluated in each search. Increasing $T$ broadens the search but requires more candidate evaluations. The parameter $B$ controls how many nodes are accepted before the selected projection space is updated again. As shown in Figure~\ref{fig:hyperparameter-sensitivity}, accuracy ranges from 84.37\% to 84.88\% across the tested combinations, indicating limited sensitivity within this range. Neither a larger candidate pool nor a larger accepted block consistently improves performance.

\FloatBarrier

%% file: sections/conclusion.tex
\section{Conclusion and Future Work}
In this work, we address continual WiFi sensing under intertwined activity and domain changes. By exploiting the intrinsic separability of WiFi sensing domains, GLSense supports activity expansion and domain adaptation through domain-specific analytic experts, each comprising an RTAP-generated projection layer and an RLS classifier.

Despite these advantages, GLSense has three limitations. As more domains arrive, the growing number of experts increases storage requirements and cumulative training cost. It also requires domain labels during training to construct and update the appropriate experts. Finally, new activity classes must be specified through supervision, rather than discovered automatically from incoming samples.

Future work will explore expert sharing and consolidation under fixed resource budgets to limit expert growth. We will also investigate domain discovery and expert assignment without domain-label supervision, together with novelty detection and incremental activity discovery to identify previously unseen activities automatically.